\documentclass[10pt,twocolumn,letterpaper]{article}

\usepackage[pagenumbers]{cvpr}  %

\ifdefined\pdfsuppressptexinfo \pdfsuppressptexinfo=-1 \fi

\usepackage{comment}

\newcommand{\fitvspace}[1]{}

\usepackage{soul}  %

\newcommand{\method}{C4RT\xspace}

\usepackage{colortbl}
\definecolor{bestcol}{HTML}{ADCEFA}
\definecolor{secondcol}{HTML}{DAE9FD}

\newcommand{\vect}[1]{\mathrm{\textbf{#1}}}

\newcommand{\fpmin}[5]{%
  \FPmin{\result}{#2}{#3}%
  \FPmin\result{\result}{#4}%
  \FPmin{#1}{\result}{#5}%
}
\newcommand{\fpmax}[5]{%
  \FPmax{\result}{#2}{#3}%
  \FPmax\result{\result}{#4}%
  \FPmax{#1}{\result}{#5}%
}

\def\fpnorm#1#2#3{%
\newcommand{#1}[1]{%
  \FPeval{\blendfactor}{(##1 - #2)/(#3 - #2)}%
  \FPeval{\xlt}{(\blendfactor * 2.0)}%
  \FPeval{\xgt}{(\blendfactor * 2.0) - 1.0}%
  \FPeval{\ylt}{(0.75)}%
  \FPeval{\ygt}{(1.0 - 0.75)}%
  \FPeval{\biaslt}{(\xlt / ((((1.0/\ylt) - 2.0)*(1.0 - \xlt))+1.0)) * 0.5}%
  \FPeval{\biasgt}{(\xgt / ((((1.0/\ygt) - 2.0)*(1.0 - \xgt))+1.0)) * 0.5 + 0.5}%
  \FPeval{\t}{\blendfactor}%
  \FPeval{\xt}{0.5}%
  \FPiflt\t\xt \FPset{\blendfactor}{\biaslt} \else \FPset{\blendfactor}{\biasgt} \fi%

  \FPeval{\blendred}{1-(\blendfactor-0.05)/(1.0-0.05)}%
  \FPmin{\blendred}{\blendred}{1.0}%
  \FPmax{\blendred}{\blendred}{0.0}%
  \FPset{\blendgreen}{\blendred}%
  \FPset{\blendblue}{1.0}%
  \FPset{\blendalpha}{0.25}%
  \FPeval{\blendblue}{ \blendalpha * \blendblue  + (1 - \blendalpha)}%
  \FPeval{\blendgreen}{\blendalpha * \blendgreen + (1 - \blendalpha)}%
  \FPeval{\blendred}{  \blendalpha * \blendred   + (1 - \blendalpha)}%
  \xdef\temp{\noexpand\cellcolor[rgb]{\blendred, \blendgreen, \blendblue}{##1}}
  \temp
  }%
}

\def\fpnorminv#1#2#3{%
\newcommand{#1}[1]{%
  \FPeval{\blendfactor}{1 - (##1 - #2)/(#3 - #2)}%
  \FPeval{\xlt}{(\blendfactor * 2.0)}%
  \FPeval{\xgt}{(\blendfactor * 2.0) - 1.0}%
  \FPeval{\ylt}{(0.75)}%
  \FPeval{\ygt}{(1.0 - 0.75)}%
  \FPeval{\biaslt}{(\xlt / ((((1.0/\ylt) - 2.0)*(1.0 - \xlt))+1.0)) * 0.5}%
  \FPeval{\biasgt}{(\xgt / ((((1.0/\ygt) - 2.0)*(1.0 - \xgt))+1.0)) * 0.5 + 0.5}%
  \FPeval{\t}{\blendfactor}%
  \FPeval{\xt}{0.5}%
  \FPiflt\t\xt \FPset{\blendfactor}{\biaslt} \else \FPset{\blendfactor}{\biasgt} \fi%

  \FPeval{\blendred}{1-(\blendfactor-0.05)/(1.0-0.05)}%
  \FPmin{\blendred}{\blendred}{1.0}%
  \FPmax{\blendred}{\blendred}{0.0}%
  \FPset{\blendgreen}{\blendred}%
  \FPset{\blendblue}{1.0}%
  \FPset{\blendalpha}{0.25}%
  \FPeval{\blendblue}{ \blendalpha * \blendblue  + (1 - \blendalpha)}%
  \FPeval{\blendgreen}{\blendalpha * \blendgreen + (1 - \blendalpha)}%
  \FPeval{\blendred}{  \blendalpha * \blendred   + (1 - \blendalpha)}%
  \xdef\temp{\noexpand\cellcolor[rgb]{\blendred, \blendgreen, \blendblue}{##1}}
  \temp
  }%
}

\newcommand{\mynormcolor}[2]{%
\FPeval{\nc}{}%

}

\def\fpnormlog#1#2#3{%
\newcommand{#1}[1]{%
  \FPln{\logval}{##1}%
  \FPln{\logmin}{#2}%
  \FPln{\logmax}{#3}%
  \FPeval{\blendfactor}{(\logval - \logmin)/(\logmax - \logmin)}%
  \FPeval{\xlt}{(\blendfactor * 2.0)}%
  \FPeval{\xgt}{(\blendfactor * 2.0) - 1.0}%
  \FPeval{\ylt}{(0.9)}%
  \FPeval{\ygt}{(1.0 - 0.9)}%
  \FPeval{\biaslt}{(\xlt / ((((1.0/\ylt) - 2.0)*(1.0 - \xlt))+1.0)) * 0.5}%
  \FPeval{\biasgt}{(\xgt / ((((1.0/\ygt) - 2.0)*(1.0 - \xgt))+1.0)) * 0.5 + 0.5}%
  \FPeval{\t}{\blendfactor}%
  \FPeval{\xt}{0.5}%
  \FPiflt\t\xt \FPset{\blendfactor}{\biaslt} \else \FPset{\blendfactor}{\biasgt} \fi%
  \FPpow{\blendfactor}{\blendfactor}{2}%
  \FPeval{\blendred}{1-(\blendfactor-0.05)/(1.0-0.05)}%
  \FPmin{\blendred}{\blendred}{1.0}%
  \FPmax{\blendred}{\blendred}{0.0}%
  \FPset{\blendgreen}{\blendred}%
  \FPset{\blendblue}{1.0}%
  \FPset{\blendalpha}{0.25}%
  \FPeval{\blendblue}{ \blendalpha * \blendblue  + (1 - \blendalpha)}%
  \FPeval{\blendgreen}{\blendalpha * \blendgreen + (1 - \blendalpha)}%
  \FPeval{\blendred}{  \blendalpha * \blendred   + (1 - \blendalpha)}%
  \xdef\temp{\noexpand\cellcolor[rgb]{\blendred, \blendgreen, \blendblue}{##1}}
  \temp
  }%
}

\def\fpnorminvlog#1#2#3{%
\newcommand{#1}[1]{%
  \FPln{\logval}{##1}%
  \FPln{\logmin}{#2}%
  \FPln{\logmax}{#3}%
  \FPeval{\blendfactor}{1 - (\logval - \logmin)/(\logmax - \logmin)}%
  \FPeval{\xlt}{(\blendfactor * 2.0)}%
  \FPeval{\xgt}{(\blendfactor * 2.0) - 1.0}%
  \FPeval{\ylt}{(0.9)}%
  \FPeval{\ygt}{(1.0 - 0.9)}%
  \FPeval{\biaslt}{(\xlt / ((((1.0/\ylt) - 2.0)*(1.0 - \xlt))+1.0)) * 0.5}%
  \FPeval{\biasgt}{(\xgt / ((((1.0/\ygt) - 2.0)*(1.0 - \xgt))+1.0)) * 0.5 + 0.5}%
  \FPeval{\t}{\blendfactor}%
  \FPeval{\xt}{0.5}%
  \FPiflt\t\xt \FPset{\blendfactor}{\biaslt} \else \FPset{\blendfactor}{\biasgt} \fi%
  \FPpow{\blendfactor}{\blendfactor}{2}%
  \FPeval{\blendred}{1-(\blendfactor-0.05)/(1.0-0.05)}%
  \FPmin{\blendred}{\blendred}{1.0}%
  \FPmax{\blendred}{\blendred}{0.0}%
  \FPset{\blendgreen}{\blendred}%
  \FPset{\blendblue}{1.0}%
  \FPset{\blendalpha}{0.25}%
  \FPeval{\blendblue}{ \blendalpha * \blendblue  + (1 - \blendalpha)}%
  \FPeval{\blendgreen}{\blendalpha * \blendgreen + (1 - \blendalpha)}%
  \FPeval{\blendred}{  \blendalpha * \blendred   + (1 - \blendalpha)}%
  \xdef\temp{\noexpand\cellcolor[rgb]{\blendred, \blendgreen, \blendblue}{##1}}
  \temp
  }%
}

\def\1n{\mathbf{1}_n}
\def\0{\mathbf{0}}
\def\1{\mathbf{1}}

\def\t{{\bf t}}

\definecolor{pink}{rgb}{0.9,0.5,0.5}
\definecolor{purple}{rgb}{0.5, 0.4, 0.8}
\definecolor{gray}{rgb}{0.3, 0.3, 0.3}
\definecolor{mygreen}{rgb}{0.2, 0.6, 0.2}

\definecolor{greena}{rgb}{0.4, 0.5, 0.1}

\definecolor{bluea}{rgb}{0, 0.4, 0.6}

\definecolor{reda}{rgb}{0.6, 0.2, 0.1}

\newcommand{\cm}[1]{}

\newcommand{\myheading}[1]{\vspace{1ex}\noindent \textbf{#1}}

\newif\ifshowsolution
\showsolutiontrue

\ifshowsolution

\else

\fi

\makeatletter
\DeclareRobustCommand\onedot{\futurelet\@let@token\@onedot}
\def\@onedot{\ifx\@let@token.\else.\null\fi\xspace}

\providecommand{\etal}{\emph{et al}\onedot}

\definecolor{graybg}{gray}{0.75} %

\definecolor{custom_red}{RGB}{231,111,81}
\definecolor{custom_green}{RGB}{42,157,143}
\definecolor{custom_dark}{RGB}{38,70,83}
\definecolor{custom_yellow}{RGB}{233,196,106}
\definecolor{custom_orange}{RGB}{244,162,97}

\newlength{\dashcellw}
\newcommand{\dashcell}[1]{\settowidth{\dashcellw}{#1}\makebox[\dashcellw][c]{--}}

\definecolor{cvprblue}{rgb}{0.21,0.49,0.74}
\usepackage[pagebackref,breaklinks,colorlinks,allcolors=cvprblue]{hyperref}

\usepackage{latexml}  %
\usepackage[nomessages]{fp}
\usepackage{amssymb}
\usepackage{booktabs}
\usepackage{threeparttable}  %

\def\confName{CVPR}
\def\confYear{2027}

\newcommand{\cmark}{\iflatexml C\else\smash{\raisebox{-0.031em}{\includegraphics[height=0.7784em]{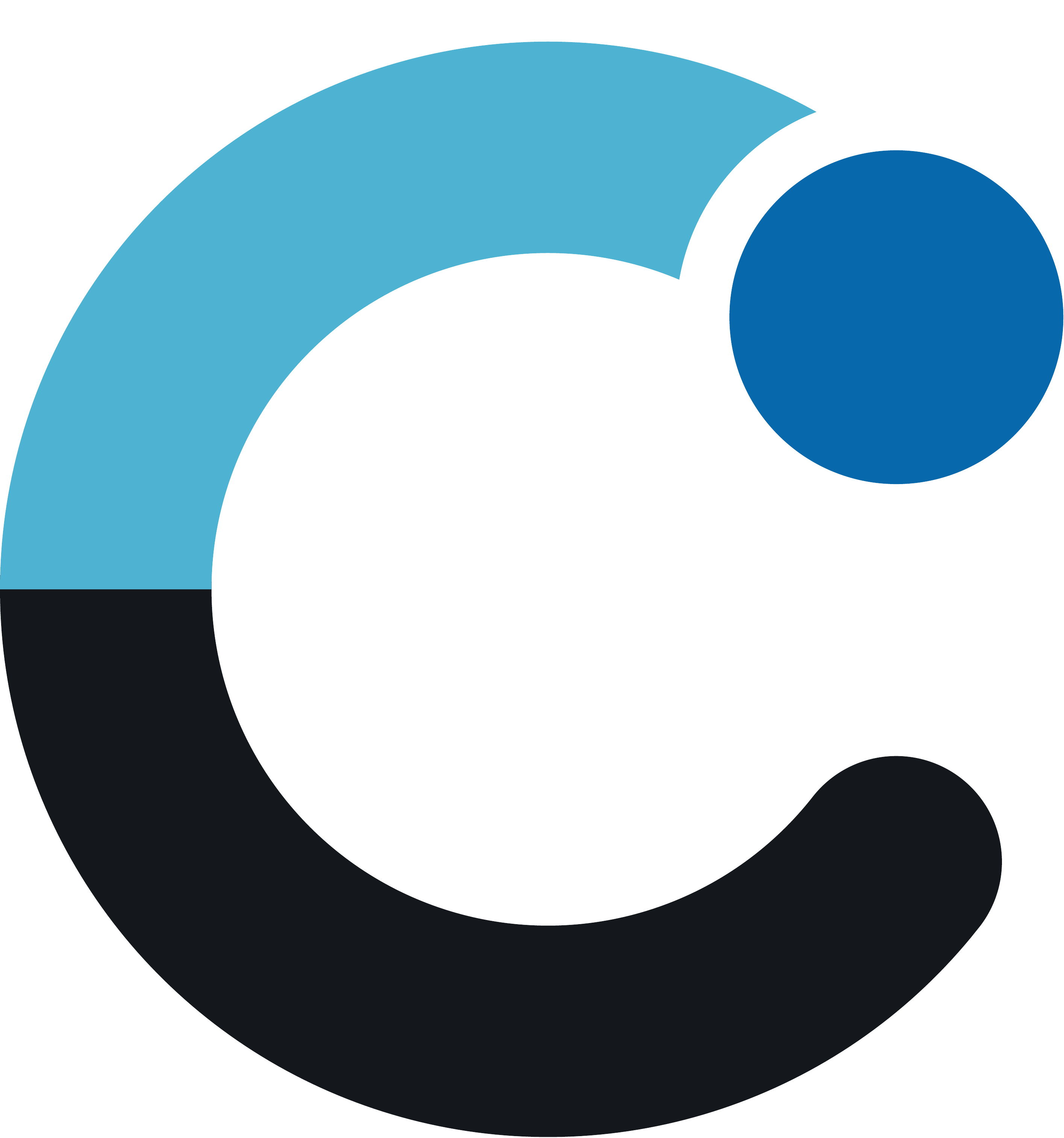}}}\kern0.035em\llap{\pdfliteral direct{3 Tr}C\pdfliteral direct{0 Tr}}\fi}
\title{\protect\cmark 4RT: Complete 4D Reconstruction and Tracking, No Surface Left Behind}

\iflatexml
\author{{Tuan Duc Ngo¹,² \quad Ahan Shabanov¹,³ \quad Adam W. Harley¹ \quad Jonathon Luiten¹ \quad Peter Hedman¹ \quad
You Xie¹ \quad Tuotuo Li¹ \quad Lei Luo¹ \quad Chuang Gan² \quad Evangelos Kalogerakis²,⁴ \quad Bo Zhu¹ \quad Numair Khan¹} \\
{¹Meta Reality Labs \quad ²UMass Amherst \quad ³Simon Fraser University \quad ⁴TU Crete \quad | \quad
Project page: \href{https://c4rt-project.github.io}{c4rt-project.github.io}}}
\else
\author{%
{\normalsize Tuan Duc Ngo$^{1,2}$ \quad Ahan Shabanov$^{1,3}$ \quad Adam W. Harley$^{1}$ \quad Jonathon Luiten$^{1}$ \quad
Peter Hedman$^{1}$ \quad You Xie$^{1}$} \\
{\normalsize Tuotuo Li$^{1}$ \quad Lei Luo$^{1}$ \quad Chuang Gan$^{2}$ \quad Evangelos Kalogerakis$^{2,4}$ \quad
Bo Zhu$^{1}$ \quad Numair Khan$^{1}$} \\[0.5em]
{\small $^{1}$Meta Reality Labs \quad $^{2}$UMass Amherst \quad $^{3}$Simon Fraser University
\quad $^{4}$TU Crete} \\[0.3em]
{\small \href{https://c4rt-project.github.io}{\texttt{c4rt-project.github.io}}}
}
\fi

\begin{document}
\twocolumn[{%
\renewcommand\twocolumn[1][]{#1}%
\maketitle
\begin{center}
  \fitvspace{-4mm}
  \centering
  \includegraphics[width=1\linewidth]{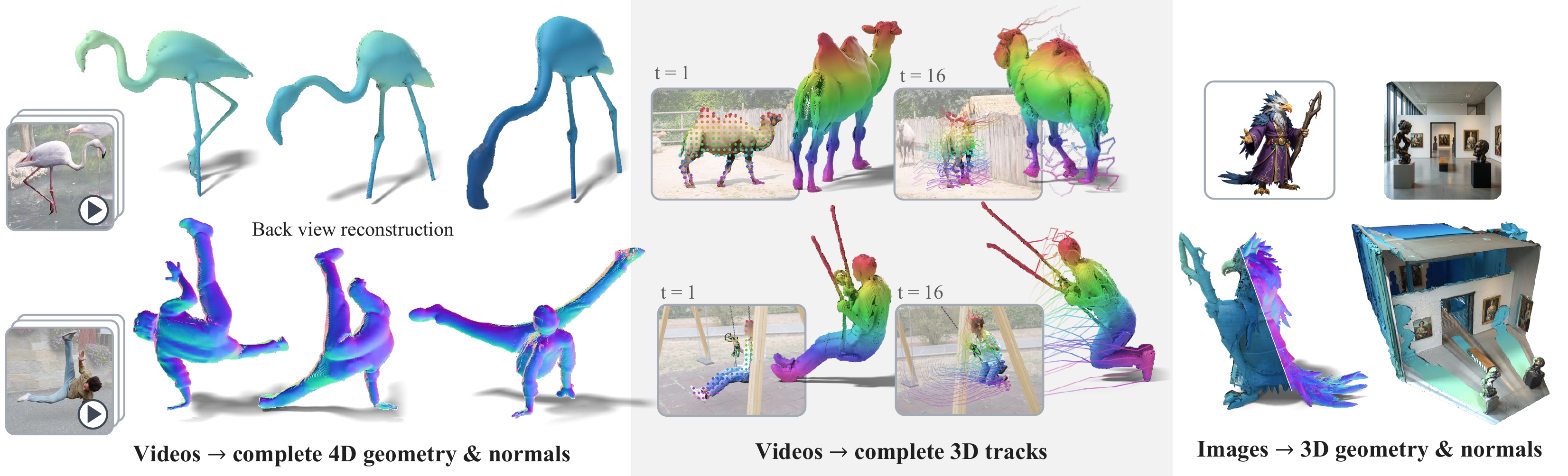}%
\par
  \captionof{figure}{\textbf{\method recovers complete, amodal, and pixel-aligned geometry
  and motion from videos and images.} Video results show temporally consistent
  geometry (\textit{left}) and 3D tracks of visible and hidden surfaces (\textit{middle}).
  Single-image results show object geometry and normals, and
  complete indoor scenes (\textit{right}). Back views reveal geometry hidden in
  the input.}
  \label{fig:teaser}
\end{center}
\vspace{1em}
}]
\begin{abstract}

Recovering complete, pixel-aligned geometry and motion from images and videos is challenging. Existing methods address only part of this task: depth estimators and point trackers recover only the visible surface, while 3D and 4D generators are not pixel-aligned. We present \method, whose \textit{Generative encoder} samples a camera-space 3D latent set per frame, encoding one plausible complete geometry that stays consistent across frames. Two lightweight query decoders read this shared representation. The \textit{Ray decoder} predicts as many surface crossings as each pixel's ray has, from the visible surface to those hidden behind it. The \textit{Motion decoder} tracks any reconstructed point, visible or hidden, between any two frames. \method achieves the lowest geometry and motion errors on Objaverse-Anim, ActionBench, and Motion80, and is competitive with dedicated 2D trackers without 2D supervision. This design generalizes to single-image 3D reconstruction, achieving strong results on object and scene reconstruction benchmarks.

\end{abstract}

\section{Introduction}
\label{sec:intro}

Many applications in robotics, AR/VR, automated driving, and physical simulation rely on recovering the geometry and motion of objects from videos. For instance, a robot may use 4D geometry to plan its motion and grasp objects.
As objects move, both visible and hidden surfaces must be reconstructed and tracked. Connecting the reconstruction to image colors, masks and 2D tracks requires a pixel-aligned representation where each 3D point is attached to the camera ray intersecting it.
Existing methods meet these requirements only partially. Depth and pointmap
estimators~\cite{dust3r,moge,depthanything3,vggt} are pixel-aligned, but recover
only the visible surface. 3D generative
models~\cite{Li2025TripoSGH3,Xiang2024Structured3L,hunyuan3d2} produce complete
shapes, but operate in an object-centric frame and require pose and scale alignment with the image. Methods building on layered depth images~\cite{lari,worldtracing,hu2024xray} predict a fixed stack
of layers at every pixel and mask out invalid points afterwards.
This small layer budget misses deeper crossings on complex objects, and raising it
increases computation and memory at every pixel, even on rays with few surfaces. While existing point tracking methods~\cite{cotracker,spatialtracker,delta,alltracker} can follow visible points across occlusions, they cannot produce trajectories on surfaces hidden in the source frames.

Complete pixel-aligned 4D geometry and tracks are hard to recover for two
reasons. First, hidden
geometry and motion are ambiguous as different shapes can explain the same
video. Regression models only produce the blurry mean{} of all possibilities. Second, the number of  surfaces and tracks can vary from pixel to pixel. Together, these constraints suggest a generative encoder--decoder architecture that samples a shared latent representation conditioned on the input, and reads out plausible complete geometry and motion through independent per-pixel queries.

We propose a method for complete, pixel-aligned reconstruction
and tracking from a monocular video  input (Table~\ref{tab:methods-compare}). Our core idea is to generate a set of 3D latents that encodes complete geometry in the camera coordinate space, and decode it with independent queries to produce a variable number of 3D points and tracks per pixel. To generate this latent set, we train a diffusion transformer~\cite{dit} with flow matching~\cite{Lipman2022FlowMF,Liu2022FlowSA} to sample one plausible completion of the hidden
surfaces. We compute this shared representation once and reuse it across all queries. Two lightweight query decoders process this representation to produce geometry and
motion. For a pixel query, the \emph{ray decoder} predicts the number of
surface intersections and their depths to create a variable-size stack of 3D points representing visible and hidden surfaces. The \emph{motion decoder} takes a
reconstructed 3D point query and predicts its displacement between a source and target frame. Together the decoders allow visible and hidden points to be reconstructed and tracked between any two frames. 

Our method achieves the best reconstruction and tracking accuracy across different 3D benchmarks. Projecting our pixel-aligned 3D tracks into the input frames yields competitive 2D tracking without explicit supervision. Our proposed architecture is general, and extends to single-image object and scene reconstruction tasks.

\section{Related Work}
\label{sec:related}

\begin{figure*}[t]
  \centering
  \includegraphics[width=0.95\linewidth]{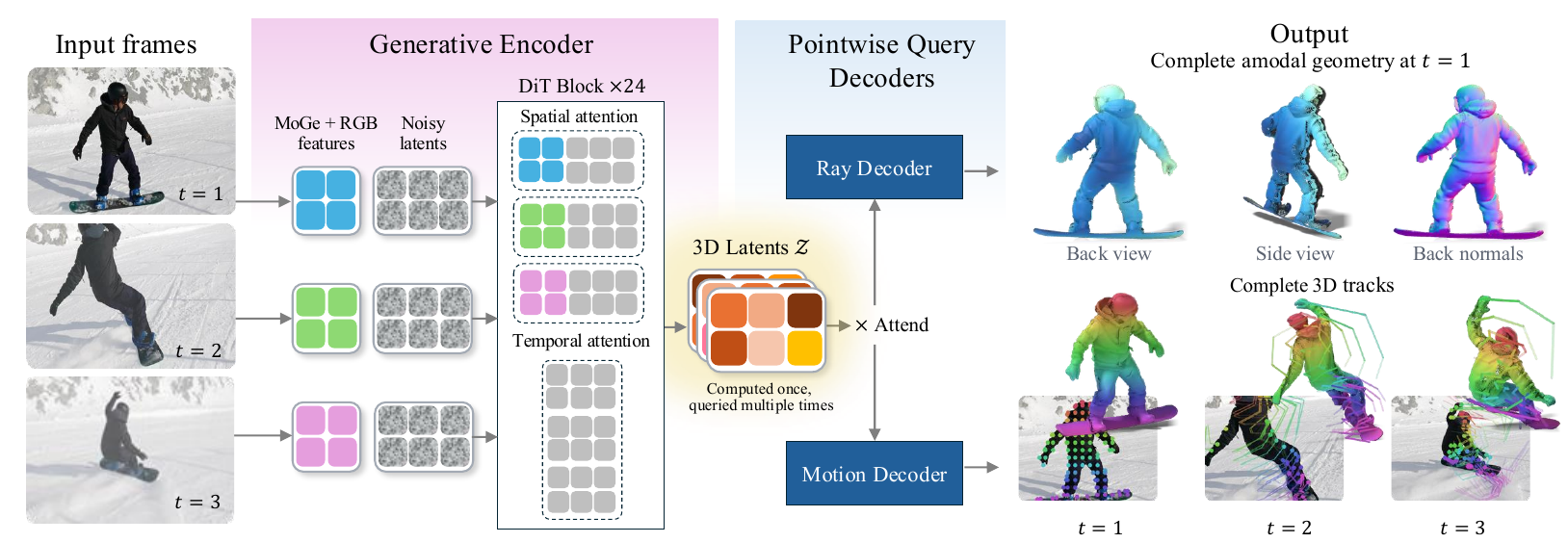}
  \caption{\textbf{Pipeline overview.} Our method reconstructs the complete amodal 3D geometry and motion of an object from a monocular video. We adopt an encoder--decoder architecture which decouples the one-time encoding of the scene from its on-demand pointwise decoding. A \emph{generative} encoder maps the input video to a set $\mathcal{Z}$ of 3D latents. Two lightweight decoders, cross-attending to $\mathcal{Z}$, predict the geometry and motion for independently queried points in both the visible and occluded regions.}
  \fitvspace{-3mm}
  \label{fig:pipeline}
\end{figure*}

\begin{table}[t]
  \centering
  \caption{\textbf{Placing our method in existing work}. Surfaces/ray denotes the number of surface intersections predicted per ray. Our method produces complete, pixel-aligned geometry and tracks. We produce a variable number of surface intersections per ray which is efficiently allocated by query-based decoders.
}
\label{tab:methods-compare}
  \small
  \footnotesize
  \setlength{\tabcolsep}{2.4pt}
  \setlength{\tabcolsep}{1.5pt}%
\renewcommand{\arraystretch}{1.15}
  \begin{tabular*}{\columnwidth}{@{\extracolsep{\fill}}lccccc@{}}
    \toprule
    \textbf{Method} & Pix.-aligned & Complete & Surfaces/ray & Video & Tracking \\
    \midrule
    TRELLIS~\cite{Xiang2024Structured3L,Xiang2025NativeAC} & -- & \checkmark & -- & -- & -- \\
    D4RT~\cite{d4rt}                 & \checkmark & -- & 1 & \checkmark & \checkmark \\
    ActionMesh~\cite{actionmesh}     & -- & \checkmark & -- & \checkmark & \checkmark \\
    WorldTracing~\cite{worldtracing} & \checkmark & \checkmark & 6 & \checkmark & -- \\
    \midrule
    \textbf{Ours}                    & \checkmark & \checkmark & Adaptive & \checkmark & \checkmark \\
    \bottomrule
  \end{tabular*}
\end{table}

\myheading{Single-view Geometry Estimation} aims to recover 3D geometry from
a single image. Most methods recover only the first surface along each
ray~\cite{dust3r,marigold,unidepth,metric3dv2,depthpro,vggt,depthanything3,pointdit,moge3}. Layered representations~\cite{shade1998ldi} go
beyond it: X-Ray~\cite{hu2024xray} generates up to eight layers from an
image as a frame sequence with a video diffusion model,
LaRI~\cite{lari} regresses five pointmaps, and
WorldTracing~\cite{worldtracing} generates six layers with flow matching.
Other methods generate complete
volumes~\cite{volfill,genrecon,buildingrome} or point clouds~\cite{nova3r,surflo}, whose
outputs do not correspond strictly to the image pixels. Our method keeps pixel alignment with a flexible number of surfaces.

\pagebreak%
\myheading{3D Shape Generation} aims to generate complete 3D shapes, usually in an
object-canonical frame. Existing methods follow two main approaches:
(1) latent vector sets, introduced by 3DShape2VecSet~\cite{shape2vecset},
which encode a surface point cloud into a compact set of latent tokens and
underpin many image-conditioned
generators~\cite{michelangelo,clay,lagem,Li2025TripoSGH3,hunyuan3d2,triposplat};
and (2) explicit structured representations%
~\cite{Xiang2024Structured3L,Xiang2025NativeAC,sam3dobjects,gaussiangpt}, such as the sparse voxel latents
of TRELLIS, TRELLIS.2, and SAM~3D%
. These models learn strong priors over
complete shapes, but most generate in an object-canonical frame and decode
implicit fields, so their output is separately aligned to the input view after
generation. SAM~3D also predicts rigid pose, but its geometry and pose may not match the
observation, while Pixal3D~\cite{pixal3d} reproduces the observed geometry but completes
unseen regions less well. We define the latent in the input camera frame and read it with
a ray decoder, so complete geometry stays pixel-aligned where every
point can be tracked.

\myheading{Dynamic 4D Reconstruction} recovers temporally consistent 3D
geometry and camera poses from
video~\cite{monst3r,cut3r,vggt,pi3,ttt3r, mapanything,depthanything3,dage,vggtomega},
and the 3D motion of the observed
points%
~\cite{delta,tapip3d,spatialtrackerv2,deltav2,vdpm,any4d,point4d,trackeverything,trackcraft3r}%
.
D4RT~\cite{d4rt} is closest to our interface: it encodes a video once and
answers independent queries of a pixel and a pair of times. However,
all of these methods model only the surfaces visible in the input. 4D generators from
video~\cite{l4gm, ss4d,mesh4d,motion324,actionmesh,sculpt4d,blarm}
recover complete motion, but in
a canonical frame without a pixel interface.
Concurrently, 4DAnything~\cite{4danything} extends SAM~3D to video, placing deformable canonical 3D
Gaussians in camera space with per-frame transforms.
In contrast, our method recovers complete, temporally
consistent geometry and the 3D motion of any point, directly in the camera frame of the
input video.

\section{Method}
\label{sec:method}

Given a monocular video of a dynamic object, our goal is to reconstruct the complete amodal 3D geometry and motion of the object across frames. Moreover, we aim to register the reconstruction to the input video so that it can be queried directly via the pixels of each frame, without any post-processing alignment steps. Thus, for a ray through any pixel, we seek to predict the points that lie at and behind the visible surface of the object, and to track these points over time. We refer to these points as the \emph{complete} geometry and to their trajectories
as the \emph{complete} motion.

Specifically, for any pixel $\vect{u}$ at timestep $t_{\mathrm{src}}$, our method first outputs the 3D geometry as the set of points $\mathcal{X}(\vect{u}, t_{\mathrm{src}}) \subseteq \mathbb{R}^3$ where the pixel ray intersects the object. The first intersection point corresponds to the visible surface, while subsequent points capture occluded surfaces. The number of intersections is allowed to vary across pixels. Given this per-frame geometry, we then predict the motion for any point $\vect{x} \in \mathcal{X}(\vect{u}, t_{\mathrm{src}})$ to a target timestep $t_{\mathrm{tgt}}$ as a displacement vector $\delta(\vect{x}, t_{\mathrm{src}}, t_\mathrm{tgt}) \in \mathbb{R}^3$.

To predict these quantities, we adopt an encoder--decoder design 
inspired by D4RT~\cite{d4rt}  which decouples the one-time encoding of the scene from its on-demand pointwise decoding. An encoder first processes the input video into a set of latent vectors to produce a global scene representation. The cost of computing this representation is independent of the scene's geometric complexity. Lightweight decoders cross-attend into the latents to predict the geometry and motion for individual query points, efficiently allocating computation to regions with complex geometry. Unlike D4RT and SRT~\cite{srt}, our method also reconstructs and tracks occluded points. To model hidden surfaces, we use a \textit{generative} encoder trained via flow matching. To supervise flow matching we train a shape VAE based on vector-set autoencoders~\cite{shape2vecset,Li2025TripoSGH3,hunyuan3d2}. Separate ray and motion decoders reconstruct geometry and motion, respectively.%

In summary, our method runs a flow matching encoder once per video to denoise a set of Gaussian noise vectors into a latent 3D representation (Section~\ref{sec:method:generative-encoder}){}. Each 3D point $\vect{x} \in \mathcal{X}(\vect{u}, t_{\mathrm{src}})$ and its motion $\delta(\vect{x}, t_{\mathrm{src}}, t_\mathrm{tgt})$ is then independently queried per pixel $\vect{u}$ and timestep $t_{\mathrm{src}}$ using lightweight decoders (Section~\ref{sec:method:decoders}). A shape VAE provides the latent representation used for training (Section~\ref{sec:method:autoencoder}).

\subsection{Generative 3D Encoder}
\label{sec:method:generative-encoder}

\begin{figure}[t]
  \centering
  \includegraphics[width=1\linewidth]{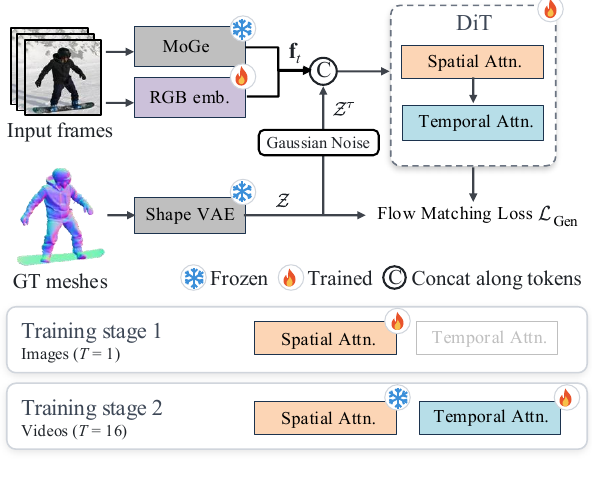}
  \caption{The \textbf{generative encoder} maps the input video frames to a sequence of 3D latents via flow matching. It consists of a 24-block DiT with alternating spatial and temporal attention layers that are trained in two stages. A separately trained Shape VAE provides the clean target latents for supervising flow matching.    }  %
  \label{fig:generative-encoder}
\end{figure}

The generative encoder completes and summarizes the geometry of the $T$
video frames as an ordered
set $\mathcal{Z}=\{\vect{z}_1,\ldots,\vect{z}_T\}$ of per-frame latents with each $\vect{z}_t\in\mathbb{R}^{2048\times32}$ encoding the  geometry of the frame in camera space. To model geometry in hidden regions, we use a diffusion transformer (DiT)~\cite{dit} that maps Gaussian noise vectors to $\mathcal{Z}$ via flow matching conditioned on the input video (Figure~\ref{fig:generative-encoder}). The input is first processed by a frozen MoGe~\cite{moge} backbone and an RGB patch embedding layer to produce image features $\vect{f}_t$ per frame. The DiT follows the
single-stream design~\cite{zimage2025}, which processes the image features and the noisy latent vectors as one sequence. Each DiT block has two types of attention layers. In the \emph{spatial} attention layer, the latent features and image tokens of one frame attend to each other. In a \emph{temporal} attention layer, the latent vectors attend across all $T$ frames, with a one-dimensional RoPE~\cite{rope} over the frame index as positional encoding.

\subsection{Pointwise Query Decoders}
\label{sec:method:decoders}

Two query decoders use the latents $\mathcal{Z}$ from the generative encoder to predict the geometry and motion at arbitrary query points: the ray decoder recovers ordered surface intersections along the ray through queried pixel $\vect{u}$; the motion decoder predicts the displacement of a queried 3D surface point $\vect{x}$ between any two frames of the clip.

\begin{figure}[t]
  \centering
  \includegraphics[width=0.9\linewidth]{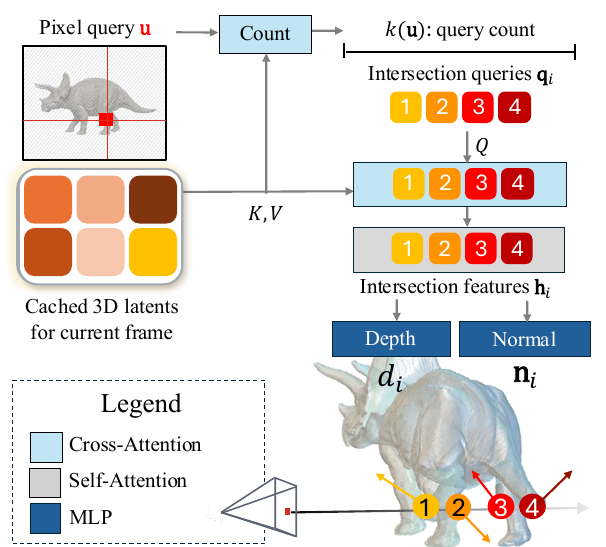}
  \caption{\textbf{Ray decoder.} For a queried pixel $\vect{u}$, a cross-attention layer over the cached 3D latents predicts the surface intersection count $k(\vect{u})$ along the ray{} ($\hat k(\vect{u}, t_{\mathrm{src}})$ in the text). A query $\vect{q}_i$ is created for each intersection, and processed through cross- and self-attention layers.{} Two MLP heads predict the depth $d_i$ and normal $\vect{n}_i$ per intersection. Here, the
  ray enters and leaves both back legs ($k(\vect{u}) = 4$).}
  \label{fig:ray-decoder}
\end{figure}

\subsubsection{Ray Decoder}
\label{sec:method:ray-decoder}
\def\rayframe{t_{\mathrm{src}}}%

The ray decoder predicts the depths and normals of a variable number of surface intersection points along a given ray (Figure~\ref{fig:ray-decoder}). Given a pixel $\vect{u}$ in frame $\rayframe$, the decoder first predicts the number of surface intersections along its ray, $\hat k(\vect{u}, \rayframe)$. This prediction comes from a learned count query cross-attending to the 3D latent set $\vect{z}_{\rayframe}$. For each intersection index $i=1, ..., \hat k(\vect{u},\rayframe)$, a query $\in\mathbb{R}^{1024}$ is constructed as:
\fitvspace{-1mm}
\begin{equation}
  \vect{q}_i=
  \gamma_{2}(\mathbf u)+\gamma_1(i),
  \label{eq:ray-query}
  \fitvspace{-1mm}
\end{equation}
where $\gamma_d(\cdot) : \mathbb{R}^d\rightarrow\mathbb{R}^{1024}$ is a $d$-dimensional Fourier embedding layer. Each query $\vect{q}_i$ cross-attends to the 3D latent set $\vect{z}_{\rayframe}$, and self-attention among all $\hat k(\vect{u}, \rayframe)$ queries of the ray then produces a feature $\vect{h}_i$ per query.
The self-attention layer allows intersection queries on the same ray to exchange information enabling distinct intersections and a near-to-far ordering across the ray.
The depth and normal at the $i$-th surface intersection are then predicted as:
\begin{equation}
\begin{gathered}
  d_i=\mathrm{MLP}_d(\vect{h}_i),\quad
  \vect{n}_i=\mathrm{MLP}_n(\vect{h}_i).
\end{gathered}
  \label{eq:crossing-feature}
\end{equation}

We model the depth as a mixture distribution~\cite{bian2026mda} to reduce flying-point artifacts near depth discontinuities. Each $d_i$ is
back-projected along its pixel ray using camera intrinsics, forming the ordered set of 3D points
$\mathcal{X}(\vect{u},\rayframe)\subseteq\mathbb{R}^3$.
The intrinsics are supplied or estimated with
MoGe~\cite{moge}.

\subsubsection{Motion Decoder}
\label{sec:method:motion}
\begin{figure}[t]
  \centering
  \includegraphics[width=0.98\linewidth]{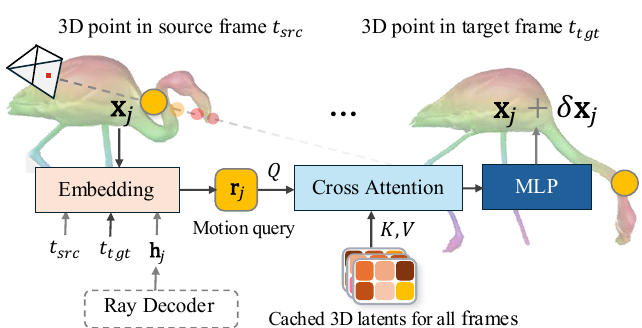}
  \caption{\textbf{Motion decoder.} A 3D point $\vect{x}_j$ in frame $t_{\mathrm{src}}$ is
  embedded with frame indices $t_{\mathrm{src}}$, $t_{\mathrm{tgt}}$, and its intersection feature $\vect{h}_j$ into a motion query
  $\vect{r}_j$. The query cross-attends to the cached 3D latents $\mathcal{Z}$ of all frames, and an MLP predicts
  the displacement $\delta\vect{x}_j$ of the point between frames $t_{\mathrm{src}}$ and $t_{\mathrm{tgt}}$. Here, $\vect{x}_j$ lies on the neck
  of the flamingo, which lowers its head between two frames.}
  \label{fig:motion-decoder}
  \fitvspace{-3mm}
\end{figure}

The motion decoder predicts the displacement of a visible or occluded 3D surface point between frames (Figure~\ref{fig:motion-decoder}). Given the set of 3D points $\mathcal{X}(\vect{u}, t_{\mathrm{src}})$ from the ray decoder, the displacement of the $j$-th point $\vect{x}_j \in \mathcal{X}(\vect{u}, t_{\mathrm{src}})$ to frame $t_{\mathrm{tgt}}$ is recovered by constructing a query $\in\mathbb{R}^{1024}$ as:
\begin{equation}
  \vect{r}_j=
  \gamma_{3}(\vect{x}_j)
  + \mathrm{MLP}\bigl(\gamma_1(t_{\mathrm{src}}) \oplus \gamma_1(t_{\mathrm{tgt}})\bigr)
  + \mathrm{MLP}(\vect{h}_j),%
\label{eq:motion-query}
\end{equation}
where $\oplus$ represents concatenation, and $\vect{h}_j$ is the intersection feature associated with $\vect{x}_j$, computed by the ray decoder at the source frame (Section~\ref{sec:method:ray-decoder}). The displacement of the point is then predicted as:
\begin{equation}
  \delta(\vect{x}_j, t_{\mathrm{src}}, t_{\mathrm{tgt}}) =\mathrm{MLP}\bigl( \mathrm{CrossAttn}(\vect{r}_j, {\mathcal{Z}})\bigr).
  \label{eq:displacement-prediction}
\end{equation}
Each point is expressed in its respective camera 
frame: $\vect{x}_j$ in frame $t_{\mathrm{src}}$,
and $\vect{x}_j+\delta(\vect{x}_j, t_{\mathrm{src}}, t_{\mathrm{tgt}})$ in frame $t_{\mathrm{tgt}}$. Therefore, if the camera
moves, $\delta$ also includes the camera-induced change. We model displacement as a mixture distribution to accommodate discontinuities between close surfaces.

\subsection{Shape VAE}
\label{sec:method:autoencoder}
\begin{figure*}[t]
  \centering
  \includegraphics[width=1.0\linewidth]{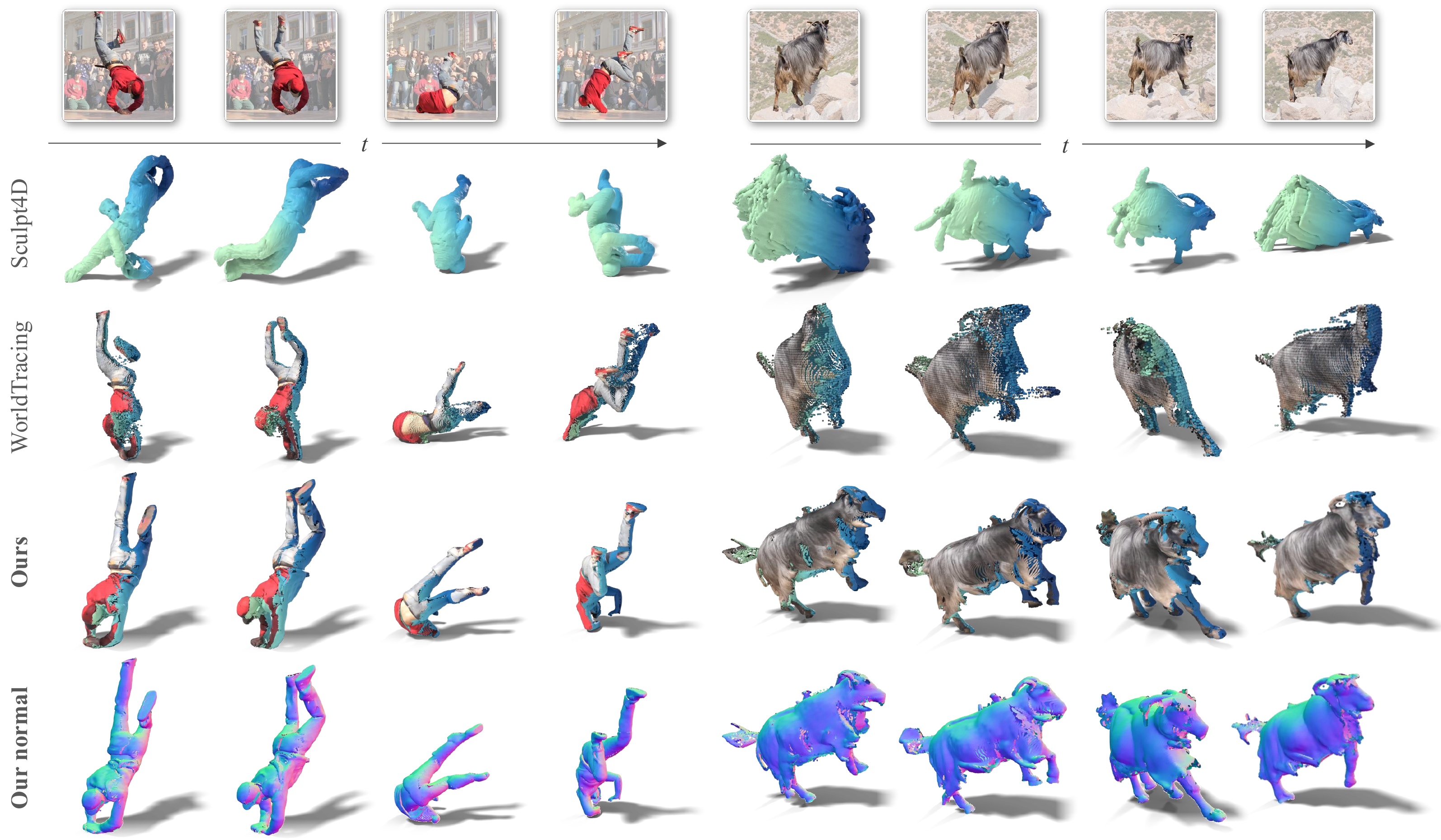}
  \caption{
  \textbf{Qualitative evaluation of video geometry.} We show the reconstruction of visible and occluded surfaces on four frames of each video by rendering from novel viewpoints. Hidden surfaces are colored by depth. Our method achieves better consistency and accuracy, and more plausibly reconstructs hidden regions compared to the baselines. The last row shows our predicted normals.}
  \fitvspace{-3mm}
  \label{fig:quali_geom}
\end{figure*}

The latents $\mathcal{Z}$ used to supervise the generative encoder and train the cross-attention layers of the query decoders are produced by a shape VAE trained on ground-truth 3D mesh data. This comprises a shape encoder based on vector-set autoencoders~\cite{shape2vecset,Li2025TripoSGH3,hunyuan3d2}, and the query-based ray decoder from Section~\ref{sec:method:ray-decoder}. The shape encoder works by sampling $51{,}200$ surface points with normals from a 3D mesh, and processing a subset of $2048$ points to produce a latent vector $\vect{z}\in\mathbb{R}^{2048\times32}$. The subset is selected via farthest-point sampling (FPS), and aggregates features from the parent set through cross-attention followed by eight self-attention layers. The resulting latent is processed by the ray decoder to produce a multi-layer pointmap in a known camera frame. Thus, when trained end-to-end, our shape encoder learns to produce a latent that varies with camera pose, and retains the spatial relationship between geometry and the observed image which the DiT relies on. The shape encoder is only used during training. At inference, the generative encoder produces the latents.

\subsection{Training Strategy}
\label{sec:method:training}

\myheading{Generative Encoder.} The DiT is trained in two stages (Figure~\ref{fig:generative-encoder}, bottom). In the first stage, we set $T=1$ and train without any temporal attention. In the second stage, we set $T=16$, and train only the zero-initialized temporal attention layers with the rest of the model frozen. However, we observe that training becomes unstable and sample quality degrades when temporal attention is naively applied across the entire denoising trajectory. To address this, we gate the residual of the temporal layers based on the denoising timestep $\tau\in[0, 1]$. Specifically, the temporal residual is scaled by a trainable $\mathrm{MLP}(\tau)$ whenever $\tau < 0.4$, and turned off otherwise. Thus, the temporal attention coordinates coarse structure across
frames at high noise levels, but each frame is denoised independently at low noise to allow recovery of fine details. Consequently, we train the temporal layers only for $\tau<0.4$.

Following Yan~\etal~\cite{triposplat}, we order the 2048 latent vectors $\vect{z}\in\mathbb{R}^{2048\times32}$ of each frame into a sequence
by matching their FPS query points (Section~\ref{sec:method:autoencoder}) to a fixed 3D Sobol
anchor~\cite{sobol1967distribution} through optimal transport. The sequence position of each latent vector is used for positional encoding. This gives the latent vectors a consistent ordering convention across training examples,
which stabilizes training and improves performance (Table~\ref{tab:abl-img}).

We train the generative encoder with the standard flow matching objective~\cite{Lipman2022FlowMF,Liu2022FlowSA}:
\begin{equation}
  \mathcal{L}_{\mathrm{Gen}}
  = \mathbb{E}_{\tau,\boldsymbol{\epsilon},\mathbf{z}}
  \bigl\|
    \mathrm{DiT}(\vect{z}_t^\tau,\vect{f}_t,\tau)
    - (\vect{z}_t-\boldsymbol{\epsilon})
  \bigr\|_2^2,
  \label{eq:rectified-flow}
\end{equation}
where $\vect{f}_t$ are image features
(Section~\ref{sec:method:generative-encoder}),
$\boldsymbol{\epsilon}$ is Gaussian noise, and
$\vect{z}_t^\tau=(1-\tau)\boldsymbol{\epsilon}+\tau\vect{z}_t$
for $\tau\in[0,1]$.

\myheading{Shape VAE.}
We train the shape VAE with peeled depth data from 3D meshes in arbitrary camera poses. We supervise all surface intersections of the ray decoder using the objective,
\begin{equation}
\begin{split}
  \mathcal{L}_{\mathrm{VAE}}={}&\mathcal{L}_{\mathrm{Depth}}
  +\lambda_{\mathrm{Mono}}\mathcal{L}_{\mathrm{Mono}}
  +\lambda_{\mathrm{Count}}\mathcal{L}_{\mathrm{Count}}\\
  &+\lambda_{\mathrm{Norm}}\mathcal{L}_{\mathrm{Norm}}
  +\lambda_{\mathrm{KL}}\mathcal{L}_{\mathrm{KL}},
\end{split}
  \label{eq:crossing-loss}
\end{equation}
where $\mathcal{L}_{\mathrm{Depth}}$ is the Gaussian-mixture negative log-likelihood of the ground-truth intersection depths~\cite{bian2026mda}, $\mathcal{L}_{\mathrm{Mono}}$ promotes correct depth ordering along each ray, $\mathcal{L}_{\mathrm{Count}}$ supervises the predicted number of surface intersections, and $\mathcal{L}_{\mathrm{Norm}}$ is a cosine loss over predicted and ground-truth surface normals. The KL term $\mathcal{L}_{\mathrm{KL}}$ regularizes the latent distribution. We use weighting factors $\lambda_{\mathrm{Mono}}=0.1$, $\lambda_{\mathrm{Count}}=0.25$, $\lambda_{\mathrm{Norm}}=0.5$, and $\lambda_{\mathrm{KL}}=0.01$. All valid surface intersections along a ray are supervised in parallel.

\myheading{Pointwise Query Decoders.}
The ray decoder is trained jointly with the shape encoder of the VAE. The motion decoder is trained with animated meshes encoded using the trained VAE to a latent set $\mathcal{Z}$. Points on the surface of the ground-truth mesh provide motion queries and displacement targets. Predicted displacements are  supervised with a mixture negative
log-likelihood loss~\cite{bian2026mda}.

\section{Experiments}
\label{sec:experiments}

\subsection{Implementation Details}
\label{sec:exp:impl}

We train our method on approximately 690K static 3D
assets and 49K animated assets curated from
Objaverse~\cite{objaverse,objaversexl}, TexVerse~\cite{texverse},
ABO~\cite{abo}, and HSSD~\cite{hssd}. The static corpus is used to train the
Shape VAE and spatial attention layers of the generative encoder, while the animated
corpus is used to train the temporal layers and motion decoder. We train the Shape VAE and motion decoder for 100K and 60K iterations
respectively. The generative encoder is trained for 200K iterations in the
spatial stage, and 30K in the temporal stage. All models use AdamW~\cite{adamw} with
$\mathrm{LR}=10^{-4}$ and cosine decay. During DiT training, we drop image conditioning with a probability of $10\%$. At inference, we sample latents in 50 integration steps with classifier-free
guidance~\cite{cfg}. While the ray decoder can be queried at any resolution, we evaluate all frames at $504\times504$. Further details are in the appendix.

\subsection{Results}
\label{sec:exp:results}

\begin{figure*}[t]
\fitvspace{-3mm}
  \centering
  \includegraphics[width=0.96\linewidth]{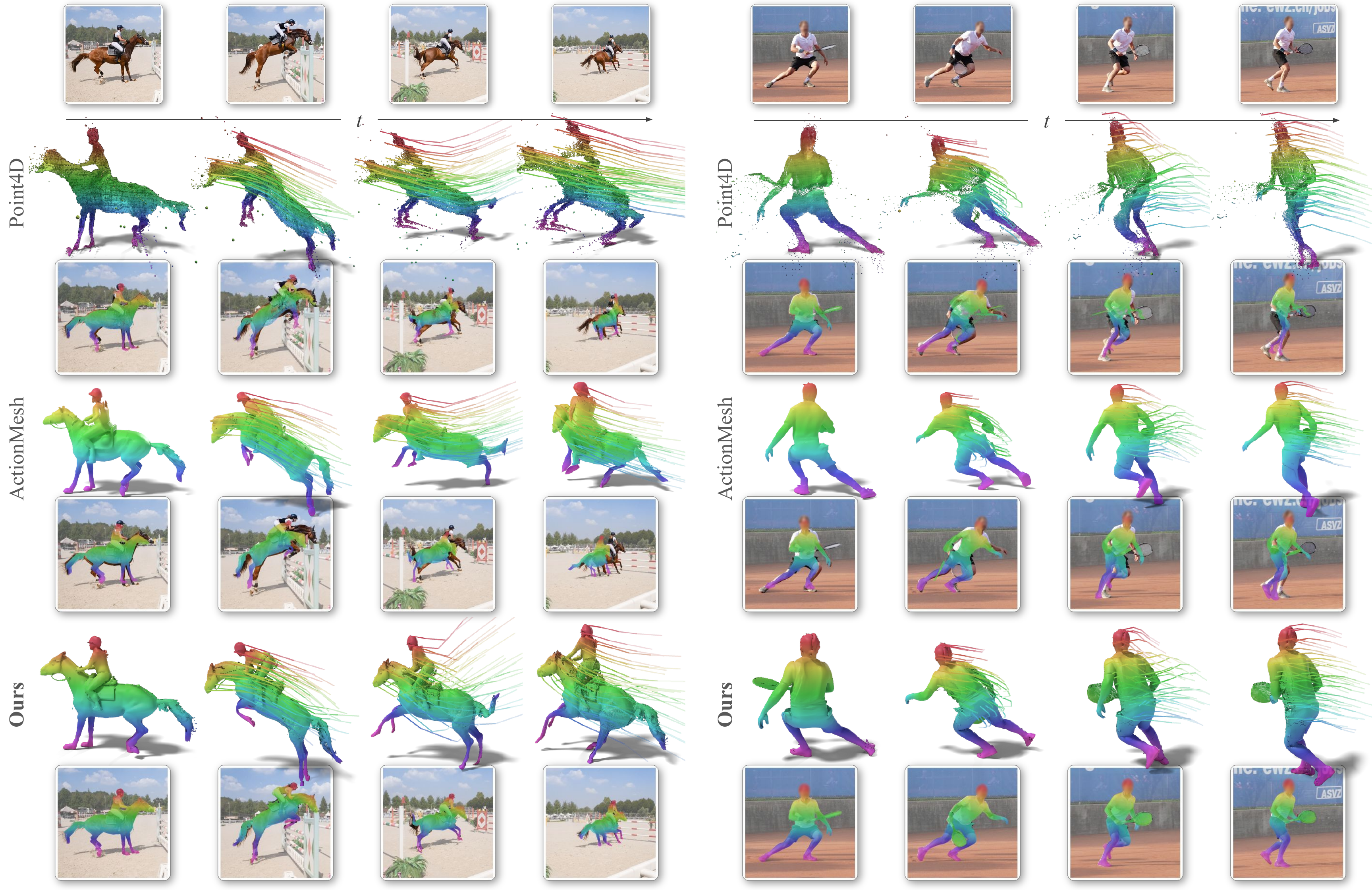}%
\caption{
  \textbf{Qualitative evaluation of 3D tracking.} We show tracks in 3D, and the projection of tracked points on the input frames. The 3D views are rendered from the far side that is not observed in the input. Surface colors correspond to tracked points across frames, and tails show recent motion. Point4D fails to reconstruct hidden surfaces, and ActionMesh projections are not aligned with the input views. Our method produces complete,
  accurate tracks that are pixel-aligned and faithfully match the input.}
  \fitvspace{-3mm}
  \label{fig:quali_tracks}
\end{figure*}

\myheading{4D reconstruction.} We evaluate our method on the Objaverse-Anim, ActionBench~\cite{actionmesh}, and Motion80~\cite{motion324} datasets. These benchmarks pair
videos of animated objects with complete deformable mesh sequences, providing ground-truth geometry and trajectories for both visible and occluded surface points in the source frame. We measure the Chamfer distance ($\times100$ in all tables) between predicted and ground-truth geometry averaged over all frames as Chamfer Distance 4D  in Table~\ref{tab:video-recon}. The
prediction of all methods is aligned to the ground truth with a $\operatorname{Sim}(3)$ transform fitted on the first frame and applied to all frames. Our
method achieves the lowest reconstruction error on all three benchmarks (Fig.~\ref{fig:quali_geom}){}. %

\myheading{Complete 3D point tracking.} We evaluate tracking quality by measuring Chamfer Motion (CD-M), which calculates
the error of visible and occluded surface-point trajectories in the source
frame~\cite{actionmesh}.
We use the motion decoder to predict the displacements
of first-frame points to other frames, and compare with 4D mesh and Gaussian
generators~\cite{gvf,mesh4d,motion324,actionmesh}. Table~\ref{tab:video-tracking-main}
reports CD-4D for the geometry reconstructed by tracked points and CD-M for
their trajectories. Our method achieves the lowest geometry and motion errors
on all three benchmarks. Qualitative results are presented in Figure~\ref{fig:quali_tracks}.

\def\vgobjanimlfgm{4.99}
\def\vgobjanimssfd{3.80}
\def\vgobjanimsculpt{5.19}
\def\vgobjanimwtrace{4.10}
\def\vgobjanimours{2.25}

\def\vgactionlfgm{7.04}
\def\vgactionssfd{5.94}
\def\vgactionsculpt{10.59}
\def\vgactionwtrace{6.96}
\def\vgactionours{5.01}

\def\vgmotionlfgm{7.14}
\def\vgmotionssfd{6.52}
\def\vgmotionsculpt{11.98}
\def\vgmotionwtrace{8.24}
\def\vgmotionours{6.08}

\fpmin{\vgobjanimmin}{\vgobjanimlfgm}{\vgobjanimssfd}{\vgobjanimsculpt}{\vgobjanimwtrace}%
\FPmin{\vgobjanimmin}{\vgobjanimmin}{\vgobjanimours}
\fpmax{\vgobjanimmax}{\vgobjanimlfgm}{\vgobjanimssfd}{\vgobjanimsculpt}{\vgobjanimwtrace}%
\FPmax{\vgobjanimmax}{\vgobjanimmax}{\vgobjanimours}
\fpnorminv{\vgobjanim}{\vgobjanimmin}{\vgobjanimmax}

\fpmin{\vgactionmin}{\vgactionlfgm}{\vgactionssfd}{\vgactionsculpt}{\vgactionwtrace}%
\FPmin{\vgactionmin}{\vgactionmin}{\vgactionours}
\fpmax{\vgactionmax}{\vgactionlfgm}{\vgactionssfd}{\vgactionsculpt}{\vgactionwtrace}%
\FPmax{\vgactionmax}{\vgactionmax}{\vgactionours}
\fpnorminv{\vgaction}{\vgactionmin}{\vgactionmax}

\fpmin{\vgmotionmin}{\vgmotionlfgm}{\vgmotionssfd}{\vgmotionsculpt}{\vgmotionwtrace}%
\FPmin{\vgmotionmin}{\vgmotionmin}{\vgmotionours}
\fpmax{\vgmotionmax}{\vgmotionlfgm}{\vgmotionssfd}{\vgmotionsculpt}{\vgmotionwtrace}%
\FPmax{\vgmotionmax}{\vgmotionmax}{\vgmotionours}
\fpnorminv{\vgmotion}{\vgmotionmin}{\vgmotionmax}

\begin{table}[t]
  \centering
  \caption{\textbf{Quantitative evaluation of video geometry}. The metrics are highlighted in blue, proportional to their percentile. We evaluate both visible and occluded surfaces. To account for generative variance, we report the  best of eight seeds per clip for each method. Our method achieves the best results on all three datasets. }
  \fitvspace{-2mm}
  \footnotesize
  \renewcommand{\arraystretch}{1.15}
  \begin{tabular}{lccc}
    \toprule
     & \textbf{Obj-Anim} & \textbf{ActionBench} & \textbf{Motion80} \\
    \cmidrule(lr){2-4}
    \textbf{Method} & \multicolumn{3}{c}{Chamfer Distance 4D $\downarrow$} \\
    \midrule
    L4GM &
    \hspace{-2mm}\vgobjanim{\vgobjanimlfgm} &
    \hspace{-2mm}\vgaction{\vgactionlfgm} &
    \hspace{-2mm}\vgmotion{\vgmotionlfgm} \\
    SS4D &
    \hspace{-2mm}\vgobjanim{\vgobjanimssfd} &
    \hspace{-2mm}\vgaction{\vgactionssfd} &
    \hspace{-2mm}\vgmotion{\vgmotionssfd} \\
    Sculpt4D &
    \hspace{-2mm}\vgobjanim{\vgobjanimsculpt} &
    \hspace{-2mm}\vgaction{\vgactionsculpt} &
    \hspace{-2mm}\vgmotion{\vgmotionsculpt} \\
    WorldTracing &
    \hspace{-2mm}\vgobjanim{\vgobjanimwtrace} &
    \hspace{-2mm}\vgaction{\vgactionwtrace} &
    \hspace{-2mm}\vgmotion{\vgmotionwtrace} \\
    \textbf{Ours} &
    \textbf{\hspace{-2mm}\vgobjanim{\vgobjanimours}} &
    \textbf{\hspace{-2mm}\vgaction{\vgactionours}} &
    \textbf{\hspace{-2mm}\vgmotion{\vgmotionours}} \\
    \bottomrule
  \end{tabular}
  \fitvspace{-1mm}
  \label{tab:video-recon}
\end{table}

\def\tkcdobjanimgvfd{5.18}
\def\tkcdobjanimmeshfd{4.47}
\def\tkcdobjanimmtf{4.58}
\def\tkcdobjanimamesh{3.80}
\def\tkcdobjanimours{2.24}

\def\tkcdactiongvfd{9.31}
\def\tkcdactionmeshfd{7.88}
\def\tkcdactionmtf{9.27}
\def\tkcdactionamesh{6.62}
\def\tkcdactionours{4.96}

\def\tkcdmotiongvfd{9.38}
\def\tkcdmotionmeshfd{7.88}
\def\tkcdmotionmtf{8.87}
\def\tkcdmotionamesh{6.79}
\def\tkcdmotionours{6.20}

\def\tkcmobjanimgvfd{13.19}
\def\tkcmobjanimmeshfd{9.45}
\def\tkcmobjanimmtf{9.41}
\def\tkcmobjanimamesh{7.45}
\def\tkcmobjanimours{3.87}

\def\tkcmactiongvfd{21.21}
\def\tkcmactionmeshfd{15.58}
\def\tkcmactionmtf{17.76}
\def\tkcmactionamesh{12.48}
\def\tkcmactionours{9.20}

\def\tkcmmotiongvfd{22.10}
\def\tkcmmotionmeshfd{16.47}
\def\tkcmmotionmtf{18.15}
\def\tkcmmotionamesh{13.90}
\def\tkcmmotionours{12.87}

\fpmin{\tkcdobjanimmin}{\tkcdobjanimgvfd}{\tkcdobjanimmeshfd}{\tkcdobjanimmtf}{\tkcdobjanimamesh}%
\FPmin{\tkcdobjanimmin}{\tkcdobjanimmin}{\tkcdobjanimours}
\fpmax{\tkcdobjanimmax}{\tkcdobjanimgvfd}{\tkcdobjanimmeshfd}{\tkcdobjanimmtf}{\tkcdobjanimamesh}%
\FPmax{\tkcdobjanimmax}{\tkcdobjanimmax}{\tkcdobjanimours}
\fpnorminv{\tkcdobjanim}{\tkcdobjanimmin}{\tkcdobjanimmax}

\fpmin{\tkcdactionmin}{\tkcdactiongvfd}{\tkcdactionmeshfd}{\tkcdactionmtf}{\tkcdactionamesh}%
\FPmin{\tkcdactionmin}{\tkcdactionmin}{\tkcdactionours}
\fpmax{\tkcdactionmax}{\tkcdactiongvfd}{\tkcdactionmeshfd}{\tkcdactionmtf}{\tkcdactionamesh}%
\FPmax{\tkcdactionmax}{\tkcdactionmax}{\tkcdactionours}
\fpnorminv{\tkcdaction}{\tkcdactionmin}{\tkcdactionmax}

\fpmin{\tkcdmotionmin}{\tkcdmotiongvfd}{\tkcdmotionmeshfd}{\tkcdmotionmtf}{\tkcdmotionamesh}%
\FPmin{\tkcdmotionmin}{\tkcdmotionmin}{\tkcdmotionours}
\fpmax{\tkcdmotionmax}{\tkcdmotiongvfd}{\tkcdmotionmeshfd}{\tkcdmotionmtf}{\tkcdmotionamesh}%
\FPmax{\tkcdmotionmax}{\tkcdmotionmax}{\tkcdmotionours}
\fpnorminv{\tkcdmotion}{\tkcdmotionmin}{\tkcdmotionmax}

\fpmin{\tkcmobjanimmin}{\tkcmobjanimgvfd}{\tkcmobjanimmeshfd}{\tkcmobjanimmtf}{\tkcmobjanimamesh}%
\FPmin{\tkcmobjanimmin}{\tkcmobjanimmin}{\tkcmobjanimours}
\fpmax{\tkcmobjanimmax}{\tkcmobjanimgvfd}{\tkcmobjanimmeshfd}{\tkcmobjanimmtf}{\tkcmobjanimamesh}%
\FPmax{\tkcmobjanimmax}{\tkcmobjanimmax}{\tkcmobjanimours}
\fpnorminv{\tkcmobjanim}{\tkcmobjanimmin}{\tkcmobjanimmax}

\fpmin{\tkcmactionmin}{\tkcmactiongvfd}{\tkcmactionmeshfd}{\tkcmactionmtf}{\tkcmactionamesh}%
\FPmin{\tkcmactionmin}{\tkcmactionmin}{\tkcmactionours}
\fpmax{\tkcmactionmax}{\tkcmactiongvfd}{\tkcmactionmeshfd}{\tkcmactionmtf}{\tkcmactionamesh}%
\FPmax{\tkcmactionmax}{\tkcmactionmax}{\tkcmactionours}
\fpnorminv{\tkcmaction}{\tkcmactionmin}{\tkcmactionmax}

\fpmin{\tkcmmotionmin}{\tkcmmotiongvfd}{\tkcmmotionmeshfd}{\tkcmmotionmtf}{\tkcmmotionamesh}%
\FPmin{\tkcmmotionmin}{\tkcmmotionmin}{\tkcmmotionours}
\fpmax{\tkcmmotionmax}{\tkcmmotiongvfd}{\tkcmmotionmeshfd}{\tkcmmotionmtf}{\tkcmmotionamesh}%
\FPmax{\tkcmmotionmax}{\tkcmmotionmax}{\tkcmmotionours}
\fpnorminv{\tkcmmotion}{\tkcmmotionmin}{\tkcmmotionmax}

\newcommand{\tkcolsep}{2pt}

\begin{table}[t]
  \centering
  \caption{\textbf{Quantitative evaluation of 3D tracking.}
  Reported as CD-4D$\downarrow$ and CD-M$\downarrow$.
  For generative methods, we report the sample with the lowest CD-4D
  among eight seeds per clip. Our method shows consistently high performance.
  Please refer to our project page{} for video results.}
  \fitvspace{-2mm}
  \footnotesize
  \setlength{\tabcolsep}{\tkcolsep}
  \renewcommand{\arraystretch}{1.15}
  \resizebox{\columnwidth}{!}{%
  \begin{tabular}{@{}lcccccc@{}}
    \toprule
    & \multicolumn{2}{c}{\textbf{Obj-Anim}}
    & \multicolumn{2}{c}{\textbf{ActionBench}}
    & \multicolumn{2}{c}{\textbf{Motion80}} \\
    \cmidrule(lr){2-3}\cmidrule(lr){4-5}\cmidrule(lr){6-7}
    \textbf{Method} & CD-4D$\downarrow$ & CD-M$\downarrow$
      & CD-4D$\downarrow$ & CD-M$\downarrow$
      & CD-4D$\downarrow$ & CD-M$\downarrow$ \\
    \midrule
    GVFD &
    \tkcdobjanim{\tkcdobjanimgvfd} & \tkcmobjanim{\tkcmobjanimgvfd} &
    \tkcdaction{\tkcdactiongvfd} & \tkcmaction{\tkcmactiongvfd} &
    \tkcdmotion{\tkcdmotiongvfd} & \tkcmmotion{\tkcmmotiongvfd} \\
    Mesh4D &
    \tkcdobjanim{\tkcdobjanimmeshfd} & \tkcmobjanim{\tkcmobjanimmeshfd} &
    \tkcdaction{\tkcdactionmeshfd} & \tkcmaction{\tkcmactionmeshfd} &
    \tkcdmotion{\tkcdmotionmeshfd} & \tkcmmotion{\tkcmmotionmeshfd} \\
    Motion 3-to-4 &
    \tkcdobjanim{\tkcdobjanimmtf} & \tkcmobjanim{\tkcmobjanimmtf} &
    \tkcdaction{\tkcdactionmtf} & \tkcmaction{\tkcmactionmtf} &
    \tkcdmotion{\tkcdmotionmtf} & \tkcmmotion{\tkcmmotionmtf} \\
    ActionMesh &
    \tkcdobjanim{\tkcdobjanimamesh} & \tkcmobjanim{\tkcmobjanimamesh} &
    \tkcdaction{\tkcdactionamesh} & \tkcmaction{\tkcmactionamesh} &
    \tkcdmotion{\tkcdmotionamesh} & \tkcmmotion{\tkcmmotionamesh} \\
    \textbf{Ours} &
    \textbf{\tkcdobjanim{\tkcdobjanimours}} & \textbf{\tkcmobjanim{\tkcmobjanimours}} &
    \textbf{\tkcdaction{\tkcdactionours}} & \textbf{\tkcmaction{\tkcmactionours}} &
    \textbf{\tkcdmotion{\tkcdmotionours}} & \textbf{\tkcmmotion{\tkcmmotionours}} \\
    \bottomrule
  \end{tabular}%
  }
  \fitvspace{-3mm}
  \label{tab:video-tracking-main}
\end{table}

\myheading{2D point tracking.} As our 3D tracks are in the input camera coordinates they allow
direct projection to 2D. Thus, we evaluate these projected tracks on real videos from
BADJA~\cite{badja}, Horse-10~\cite{horse10} and TAP-Vid-DAVIS~\cite{tapvid}
(DAVIS-FG, foreground points only)
against 2D~\cite{deltav2,alltracker,cowtracker} and 4D~\cite{point4d,trackeverything} point tracking methods in
Table~\ref{tab:track2d}.{} All methods are evaluated on 16-frame
clips with the same first-frame foreground queries. Our method uses
mask-guided crops, while the baselines use full RGB frames, their default input
(Table~\ref{tab:supp:track2d-crops} compares all on crops).{} An affine mapping restores projected tracks to the
original image coordinates.
Following TAP-Vid~\cite{tapvid}, we report $\delta^{x}_{\mathrm{avg}}\uparrow$, the average tracking accuracy over
multiple pixel thresholds, and PCK@4px$\uparrow$, the percentage of points
within four pixels of ground truth, both on frames where the point is visible.
Our model achieves competitive 2D tracking accuracy
without 2D tracking supervision.

\def\ptdxbadjadlt{36.79}
\def\ptdxbadjaalltr{44.69}
\def\ptdxbadjacowtr{43.20}
\def\ptdxbadjaptfd{33.01}
\def\ptdxbadjatev{26.64}
\def\ptdxbadjaours{50.21}

\def\ptdxhorsedlt{36.72}
\def\ptdxhorsealltr{43.29}
\def\ptdxhorsecowtr{48.62}
\def\ptdxhorseptfd{25.76}
\def\ptdxhorsetev{28.53}
\def\ptdxhorseours{55.94}

\def\ptdxdavisdlt{79.45}
\def\ptdxdavisalltr{83.79}
\def\ptdxdaviscowtr{81.21}
\def\ptdxdavisptfd{47.18}
\def\ptdxdavistev{59.05}
\def\ptdxdavisours{75.37}

\def\ptpckbadjadlt{36.9}
\def\ptpckbadjaalltr{43.9}
\def\ptpckbadjacowtr{41.9}
\def\ptpckbadjaptfd{23.5}
\def\ptpckbadjatev{22.1}
\def\ptpckbadjaours{54.0}

\def\ptpckhorsedlt{36.4}
\def\ptpckhorsealltr{45.0}
\def\ptpckhorsecowtr{51.5}
\def\ptpckhorseptfd{15.4}
\def\ptpckhorsetev{26.4}
\def\ptpckhorseours{61.3}

\def\ptpckdavisdlt{85.9}
\def\ptpckdavisalltr{91.6}
\def\ptpckdaviscowtr{89.0}
\def\ptpckdavisptfd{45.2}
\def\ptpckdavistev{64.4}
\def\ptpckdavisours{83.8}

\fpmin{\ptdxbadjamin}{\ptdxbadjadlt}{\ptdxbadjaalltr}{\ptdxbadjacowtr}{\ptdxbadjaptfd}%
\FPmin{\ptdxbadjamin}{\ptdxbadjamin}{\ptdxbadjatev}%
\FPmin{\ptdxbadjamin}{\ptdxbadjamin}{\ptdxbadjaours}%
\fpmax{\ptdxbadjamax}{\ptdxbadjadlt}{\ptdxbadjaalltr}{\ptdxbadjacowtr}{\ptdxbadjaptfd}%
\FPmax{\ptdxbadjamax}{\ptdxbadjamax}{\ptdxbadjatev}%
\FPmax{\ptdxbadjamax}{\ptdxbadjamax}{\ptdxbadjaours}
\fpnorm{\ptdxbadja}{\ptdxbadjamin}{\ptdxbadjamax}

\fpmin{\ptdxhorsemin}{\ptdxhorsedlt}{\ptdxhorsealltr}{\ptdxhorsecowtr}{\ptdxhorseptfd}%
\FPmin{\ptdxhorsemin}{\ptdxhorsemin}{\ptdxhorsetev}%
\FPmin{\ptdxhorsemin}{\ptdxhorsemin}{\ptdxhorseours}%
\fpmax{\ptdxhorsemax}{\ptdxhorsedlt}{\ptdxhorsealltr}{\ptdxhorsecowtr}{\ptdxhorseptfd}%
\FPmax{\ptdxhorsemax}{\ptdxhorsemax}{\ptdxhorsetev}%
\FPmax{\ptdxhorsemax}{\ptdxhorsemax}{\ptdxhorseours}
\fpnorm{\ptdxhorse}{\ptdxhorsemin}{\ptdxhorsemax}

\fpmin{\ptdxdavismin}{\ptdxdavisdlt}{\ptdxdavisalltr}{\ptdxdaviscowtr}{\ptdxdavisptfd}%
\FPmin{\ptdxdavismin}{\ptdxdavismin}{\ptdxdavistev}%
\FPmin{\ptdxdavismin}{\ptdxdavismin}{\ptdxdavisours}%
\fpmax{\ptdxdavismax}{\ptdxdavisdlt}{\ptdxdavisalltr}{\ptdxdaviscowtr}{\ptdxdavisptfd}%
\FPmax{\ptdxdavismax}{\ptdxdavismax}{\ptdxdavistev}%
\FPmax{\ptdxdavismax}{\ptdxdavismax}{\ptdxdavisours}
\fpnorm{\ptdxdavis}{\ptdxdavismin}{\ptdxdavismax}

\fpmin{\ptpckbadjamin}{\ptpckbadjadlt}{\ptpckbadjaalltr}{\ptpckbadjacowtr}{\ptpckbadjaptfd}%
\FPmin{\ptpckbadjamin}{\ptpckbadjamin}{\ptpckbadjatev}%
\FPmin{\ptpckbadjamin}{\ptpckbadjamin}{\ptpckbadjaours}%
\fpmax{\ptpckbadjamax}{\ptpckbadjadlt}{\ptpckbadjaalltr}{\ptpckbadjacowtr}{\ptpckbadjaptfd}%
\FPmax{\ptpckbadjamax}{\ptpckbadjamax}{\ptpckbadjatev}%
\FPmax{\ptpckbadjamax}{\ptpckbadjamax}{\ptpckbadjaours}
\fpnorm{\ptpckbadja}{\ptpckbadjamin}{\ptpckbadjamax}

\fpmin{\ptpckhorsemin}{\ptpckhorsedlt}{\ptpckhorsealltr}{\ptpckhorsecowtr}{\ptpckhorseptfd}%
\FPmin{\ptpckhorsemin}{\ptpckhorsemin}{\ptpckhorsetev}%
\FPmin{\ptpckhorsemin}{\ptpckhorsemin}{\ptpckhorseours}%
\fpmax{\ptpckhorsemax}{\ptpckhorsedlt}{\ptpckhorsealltr}{\ptpckhorsecowtr}{\ptpckhorseptfd}%
\FPmax{\ptpckhorsemax}{\ptpckhorsemax}{\ptpckhorsetev}%
\FPmax{\ptpckhorsemax}{\ptpckhorsemax}{\ptpckhorseours}
\fpnorm{\ptpckhorse}{\ptpckhorsemin}{\ptpckhorsemax}

\fpmin{\ptpckdavismin}{\ptpckdavisdlt}{\ptpckdavisalltr}{\ptpckdaviscowtr}{\ptpckdavisptfd}%
\FPmin{\ptpckdavismin}{\ptpckdavismin}{\ptpckdavistev}%
\FPmin{\ptpckdavismin}{\ptpckdavismin}{\ptpckdavisours}%
\fpmax{\ptpckdavismax}{\ptpckdavisdlt}{\ptpckdavisalltr}{\ptpckdaviscowtr}{\ptpckdavisptfd}%
\FPmax{\ptpckdavismax}{\ptpckdavismax}{\ptpckdavistev}%
\FPmax{\ptpckdavismax}{\ptpckdavismax}{\ptpckdavisours}
\fpnorm{\ptpckdavis}{\ptpckdavismin}{\ptpckdavismax}

\newcommand{\ptcolsep}{2pt}
\newcommand{\ptgroupsep}{5pt}

\begin{table}[t]
  \centering
  \caption{\textbf{2D point tracking evaluation}. Our method achieves competitive performance with SoTA  2D tracking methods, while reconstructing the complete 4D geometry and motion. }
  \footnotesize
  \setlength{\tabcolsep}{\ptcolsep}
  \renewcommand{\arraystretch}{1.15}
  \resizebox{\columnwidth}{!}{%
  \begin{tabular}{@{}lccc@{\hspace{\ptgroupsep}}ccc}
    \toprule
     & \textbf{BADJA} & \textbf{Horse-10} & \textbf{DAVIS-FG}
    & \textbf{BADJA} & \textbf{Horse-10} & \textbf{DAVIS-FG} \\
    \cmidrule(lr){2-7}
    \textbf{Method} & \multicolumn{3}{c@{\hspace{\ptgroupsep}}}{$\delta^{x}_{\mathrm{avg}}$ (\%) $\uparrow$}
    & \multicolumn{3}{c}{PCK@4px (\%) $\uparrow$} \\
    \midrule
    DELTAv2 &
    \hspace{-2mm}\ptdxbadja{\ptdxbadjadlt} &
    \hspace{-2mm}\ptdxhorse{\ptdxhorsedlt} &
    \hspace{-2mm}\ptdxdavis{\ptdxdavisdlt} &
    \hspace{-2mm}\ptpckbadja{\ptpckbadjadlt} &
    \hspace{-2mm}\ptpckhorse{\ptpckhorsedlt} &
    \hspace{-2mm}\ptpckdavis{\ptpckdavisdlt} \\
    AllTracker &
    \hspace{-2mm}\ptdxbadja{\ptdxbadjaalltr} &
    \hspace{-2mm}\ptdxhorse{\ptdxhorsealltr} &
    \textbf{\hspace{-2mm}\ptdxdavis{\ptdxdavisalltr}} &
    \hspace{-2mm}\ptpckbadja{\ptpckbadjaalltr} &
    \hspace{-2mm}\ptpckhorse{\ptpckhorsealltr} &
    \textbf{\hspace{-2mm}\ptpckdavis{\ptpckdavisalltr}} \\
    CoWTracker &
    \hspace{-2mm}\ptdxbadja{\ptdxbadjacowtr} &
    \hspace{-2mm}\ptdxhorse{\ptdxhorsecowtr} &
    \hspace{-2mm}\ptdxdavis{\ptdxdaviscowtr} &
    \hspace{-2mm}\ptpckbadja{\ptpckbadjacowtr} &
    \hspace{-2mm}\ptpckhorse{\ptpckhorsecowtr} &
    \hspace{-2mm}\ptpckdavis{\ptpckdaviscowtr} \\
    \midrule
    Point4D &
    \hspace{-2mm}\ptdxbadja{\ptdxbadjaptfd} &
    \hspace{-2mm}\ptdxhorse{\ptdxhorseptfd} &
    \hspace{-2mm}\ptdxdavis{\ptdxdavisptfd} &
    \hspace{-2mm}\ptpckbadja{\ptpckbadjaptfd} &
    \hspace{-2mm}\ptpckhorse{\ptpckhorseptfd} &
    \hspace{-2mm}\ptpckdavis{\ptpckdavisptfd} \\
    TrackEverything &
    \hspace{-2mm}\ptdxbadja{\ptdxbadjatev} &
    \hspace{-2mm}\ptdxhorse{\ptdxhorsetev} &
    \hspace{-2mm}\ptdxdavis{\ptdxdavistev} &
    \hspace{-2mm}\ptpckbadja{\ptpckbadjatev} &
    \hspace{-2mm}\ptpckhorse{\ptpckhorsetev} &
    \hspace{-2mm}\ptpckdavis{\ptpckdavistev} \\
    \textbf{Ours} &
    \textbf{\hspace{-2mm}\ptdxbadja{\ptdxbadjaours}} &
    \textbf{\hspace{-2mm}\ptdxhorse{\ptdxhorseours}} &
    \hspace{-2mm}\ptdxdavis{\ptdxdavisours} &
    \textbf{\hspace{-2mm}\ptpckbadja{\ptpckbadjaours}} &
    \textbf{\hspace{-2mm}\ptpckhorse{\ptpckhorseours}} &
    \hspace{-2mm}\ptpckdavis{\ptpckdavisours} \\
    \bottomrule
  \end{tabular}%
  }
  \fitvspace{-5mm}
  \label{tab:track2d}
\end{table}

\myheading{Single-image 3D reconstruction.}{} Our method extends directly to images as special cases of videos with $T=1$. In Table~\ref{tab:image-reconstruction} we evaluate single-image 3D reconstruction on held-out objects from the Objaverse-1~\cite{objaverse},
Toys4K~\cite{toys4k}, TexVerse~\cite{texverse},
and GSO~\cite{GSO} datasets. We report the 3D Chamfer distance (best of eight seeds for generative methods, also in Table~\ref{tab:scene-recon}) after aligning the prediction of each method to ground truth using ICP~\cite{besl1992icp}. For the pixel-aligned baselines we also report absolute relative error (Rel,~in~\%) on visible surface depth (affine-aligned with ground truth~\cite{moge}). Our method achieves the lowest error on all four benchmarks.

\begin{figure}[t]
  \centering
  \includegraphics[width=1.0\linewidth]{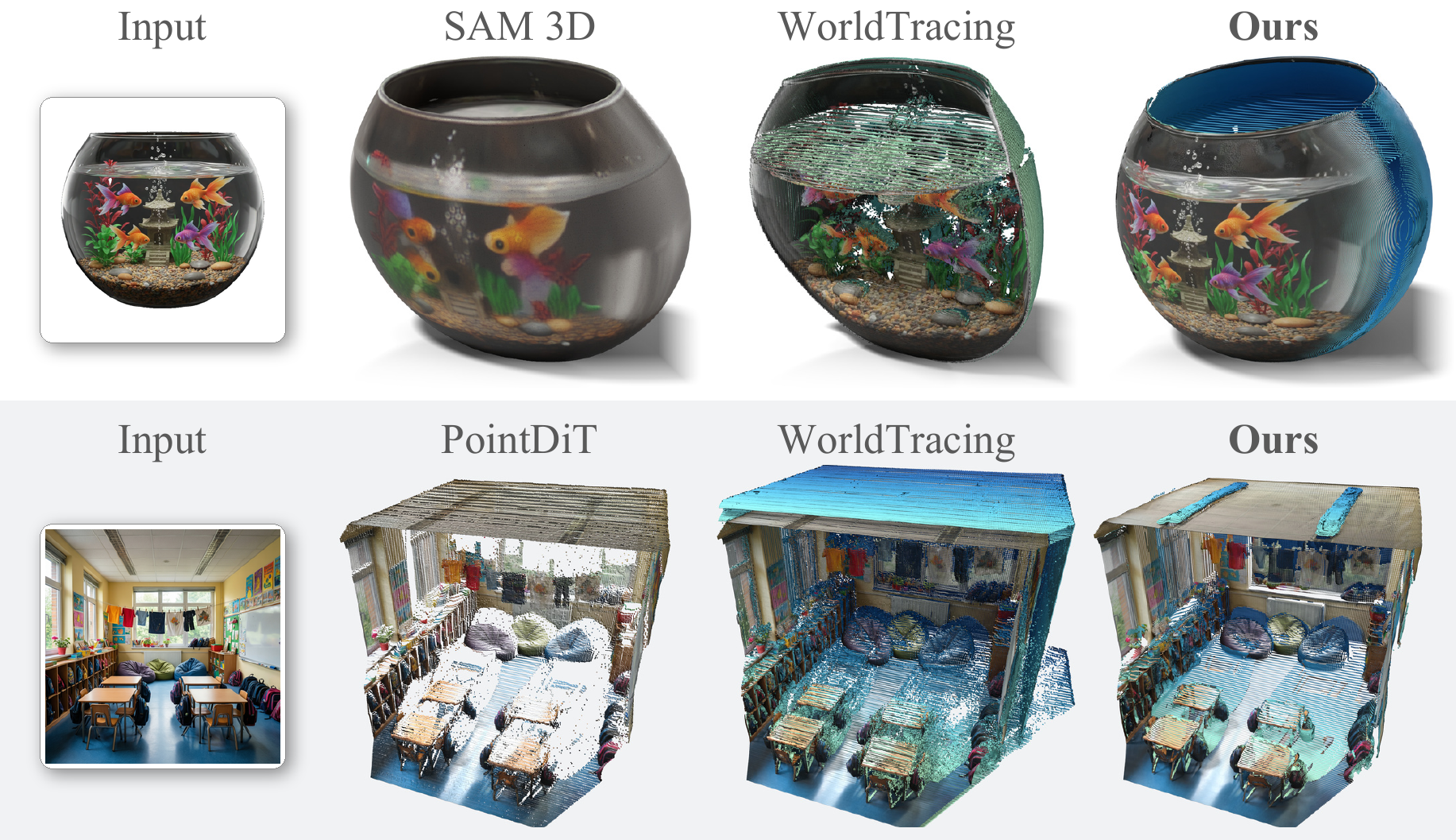}
\fitvspace{-3mm}
  \caption{\textbf{Top:} Our trained video model generalizes to the single-image{} 3D reconstruction task, producing high quality pixel-aligned 3D geometry. \textbf{Bottom:} Retrained on scene data, our method yields complete and accurate single-image scene reconstructions with fewer floating points than WorldTracing~\cite{worldtracing}.  }
  \fitvspace{-7mm}
  \label{fig:quali}
\end{figure}

\myheading{Single-image scene reconstruction.} While we train on object-centric datasets due to the availability of animated assets, our method is not inherently constrained to object reconstruction only. To test this, we retrain our model on static scene data, and evaluate on held-out rooms of 3D-FRONT~\cite{3dfront} and
SAGE-10k~\cite{sage10k}, and on real images from SCRREAM~\cite{scrream} in Table~\ref{tab:scene-recon}. We achieve the lowest error on complete scene geometry across all
three benchmarks, and produce depth results that are competitive with SoTA methods, thus showing that our encoder--decoder architecture for complete reconstruction is generalizable (Fig.~\ref{fig:quali}).

\def\irobjvlari{6.25}
\def\irobjvwtrace{3.57}
\def\irobjvsam{3.12}
\def\irobjvours{2.08}

\def\irtoyslari{5.58}
\def\irtoyswtrace{3.30}
\def\irtoyssam{2.76}
\def\irtoysours{1.86}

\def\irgsolari{6.65}
\def\irgsowtrace{4.24}
\def\irgsosam{3.52}
\def\irgsoours{2.52}

\def\irtexvlari{6.32}
\def\irtexvwtrace{4.16}
\def\irtexvsam{3.48}
\def\irtexvours{2.44}

\fpmin{\irobjvmin}{\irobjvlari}{\irobjvwtrace}{\irobjvsam}{\irobjvours}
\fpmax{\irobjvmax}{\irobjvlari}{\irobjvwtrace}{\irobjvsam}{\irobjvours}
\fpnorminv{\irobjv}{\irobjvmin}{\irobjvmax}

\fpmin{\irtoysmin}{\irtoyslari}{\irtoyswtrace}{\irtoyssam}{\irtoysours}
\fpmax{\irtoysmax}{\irtoyslari}{\irtoyswtrace}{\irtoyssam}{\irtoysours}
\fpnorminv{\irtoys}{\irtoysmin}{\irtoysmax}

\fpmin{\irgsomin}{\irgsolari}{\irgsowtrace}{\irgsosam}{\irgsoours}
\fpmax{\irgsomax}{\irgsolari}{\irgsowtrace}{\irgsosam}{\irgsoours}
\fpnorminv{\irgso}{\irgsomin}{\irgsomax}

\fpmin{\irtexvmin}{\irtexvlari}{\irtexvwtrace}{\irtexvsam}{\irtexvours}
\fpmax{\irtexvmax}{\irtexvlari}{\irtexvwtrace}{\irtexvsam}{\irtexvours}
\fpnorminv{\irtexv}{\irtexvmin}{\irtexvmax}

\def\irrelobjvlari{2.23}
\def\irrelobjvwtrace{1.86}
\def\irrelobjvours{0.82}
\fpmin{\irrelobjvmin}{\irrelobjvlari}{\irrelobjvwtrace}{\irrelobjvours}{\irrelobjvours}
\fpmax{\irrelobjvmax}{\irrelobjvlari}{\irrelobjvwtrace}{\irrelobjvours}{\irrelobjvours}
\fpnorminv{\irrelobjv}{\irrelobjvmin}{\irrelobjvmax}

\def\irreltoyslari{1.70}
\def\irreltoyswtrace{1.61}
\def\irreltoysours{0.59}
\fpmin{\irreltoysmin}{\irreltoyslari}{\irreltoyswtrace}{\irreltoysours}{\irreltoysours}
\fpmax{\irreltoysmax}{\irreltoyslari}{\irreltoyswtrace}{\irreltoysours}{\irreltoysours}
\fpnorminv{\irreltoys}{\irreltoysmin}{\irreltoysmax}

\def\irrelgsolari{2.08}
\def\irrelgsowtrace{1.72}
\def\irrelgsoours{0.83}
\fpmin{\irrelgsomin}{\irrelgsolari}{\irrelgsowtrace}{\irrelgsoours}{\irrelgsoours}
\fpmax{\irrelgsomax}{\irrelgsolari}{\irrelgsowtrace}{\irrelgsoours}{\irrelgsoours}
\fpnorminv{\irrelgso}{\irrelgsomin}{\irrelgsomax}

\def\irreltexvlari{2.11}
\def\irreltexvwtrace{1.93}
\def\irreltexvours{0.81}
\fpmin{\irreltexvmin}{\irreltexvlari}{\irreltexvwtrace}{\irreltexvours}{\irreltexvours}
\fpmax{\irreltexvmax}{\irreltexvlari}{\irreltexvwtrace}{\irreltexvours}{\irreltexvours}
\fpnorminv{\irreltexv}{\irreltexvmin}{\irreltexvmax}

\newcommand{\ircolsep}{1.5pt}

\begin{table}[t]
  \centering
  \caption{\textbf{Single-image 3D reconstruction}. We evaluate Chamfer Distance 3D$\downarrow$ on complete geometry, and --- for pixel-aligned methods --- absolute relative error Rel$\downarrow$ on visible surface depth.}
  \footnotesize
  \setlength{\tabcolsep}{\ircolsep}
  \renewcommand{\arraystretch}{1.15}
  \resizebox{\columnwidth}{!}{%
  \begin{tabular}{@{}lcccccccc@{}}
    \toprule
    & \multicolumn{2}{c}{\textbf{Objaverse-1}}
    & \multicolumn{2}{c}{\textbf{Toys4K}}
    & \multicolumn{2}{c}{\textbf{GSO}}
    & \multicolumn{2}{c}{\textbf{TexVerse}} \\
    \cmidrule(lr){2-9}
    \textbf{Method} & CD-3D & Rel & CD-3D & Rel & CD-3D & Rel & CD-3D & Rel \\
    \midrule
    SAM 3D & \irobjv{\irobjvsam} & \dashcell{0.00} & \irtoys{\irtoyssam} & \dashcell{0.00} & \irgso{\irgsosam} & \dashcell{0.00} & \irtexv{\irtexvsam} & \dashcell{0.00} \\
    \midrule
    LaRI & \irobjv{\irobjvlari} & \irrelobjv{\irrelobjvlari} & \irtoys{\irtoyslari} & \irreltoys{\irreltoyslari} & \irgso{\irgsolari} & \irrelgso{\irrelgsolari} & \irtexv{\irtexvlari} & \irreltexv{\irreltexvlari} \\
    WorldTracing & \irobjv{\irobjvwtrace} & \irrelobjv{\irrelobjvwtrace} & \irtoys{\irtoyswtrace} & \irreltoys{\irreltoyswtrace} & \irgso{\irgsowtrace} & \irrelgso{\irrelgsowtrace} & \irtexv{\irtexvwtrace} & \irreltexv{\irreltexvwtrace} \\
    \textbf{Ours} & \textbf{\irobjv{\irobjvours}} & \textbf{\irrelobjv{\irrelobjvours}} & \textbf{\irtoys{\irtoysours}} & \textbf{\irreltoys{\irreltoysours}} & \textbf{\irgso{\irgsoours}} & \textbf{\irrelgso{\irrelgsoours}} & \textbf{\irtexv{\irtexvours}} & \textbf{\irreltexv{\irreltexvours}} \\
    \bottomrule
  \end{tabular}%
  }
  \label{tab:image-reconstruction}
  \label{tab:image-main}
\end{table}

\def\scfrontwtrace{13.7}
\def\scfrontours{6.8}

\def\scsagewtrace{9.8}
\def\scsageours{5.3}

\def\scscrwtrace{10.2}
\def\scscrours{5.4}

\fpmin{\scfrontmin}{\scfrontwtrace}{\scfrontours}{\scfrontwtrace}{\scfrontours}
\fpmax{\scfrontmax}{\scfrontwtrace}{\scfrontours}{\scfrontwtrace}{\scfrontours}
\fpnorminv{\scfront}{\scfrontmin}{\scfrontmax}

\fpmin{\scsagemin}{\scsagewtrace}{\scsageours}{\scsagewtrace}{\scsageours}
\fpmax{\scsagemax}{\scsagewtrace}{\scsageours}{\scsagewtrace}{\scsageours}
\fpnorminv{\scsage}{\scsagemin}{\scsagemax}

\fpmin{\scscrmin}{\scscrwtrace}{\scscrours}{\scscrwtrace}{\scscrours}
\fpmax{\scscrmax}{\scscrwtrace}{\scscrours}{\scscrwtrace}{\scscrours}
\fpnorminv{\scscr}{\scscrmin}{\scscrmax}

\def\scabsfrontvggt{1.34}
\def\scabsfrontdepth{0.96}
\def\scabsfrontpdit{1.20}
\def\scabsfrontwtrace{0.98}
\def\scabsfrontours{0.75}
\fpmin{\scabsfrontmin}{\scabsfrontvggt}{\scabsfrontdepth}{\scabsfrontpdit}{\scabsfrontwtrace}
\FPmin{\scabsfrontmin}{\scabsfrontmin}{\scabsfrontours}
\fpmax{\scabsfrontmax}{\scabsfrontvggt}{\scabsfrontdepth}{\scabsfrontpdit}{\scabsfrontwtrace}
\FPmax{\scabsfrontmax}{\scabsfrontmax}{\scabsfrontours}
\fpnorminv{\scabsfront}{\scabsfrontmin}{\scabsfrontmax}

\def\scabssagevggt{1.48}
\def\scabssagedepth{1.06}
\def\scabssagepdit{1.24}
\def\scabssagewtrace{1.23}
\def\scabssageours{0.87}
\fpmin{\scabssagemin}{\scabssagevggt}{\scabssagedepth}{\scabssagepdit}{\scabssagewtrace}
\FPmin{\scabssagemin}{\scabssagemin}{\scabssageours}
\fpmax{\scabssagemax}{\scabssagevggt}{\scabssagedepth}{\scabssagepdit}{\scabssagewtrace}
\FPmax{\scabssagemax}{\scabssagemax}{\scabssageours}
\fpnorminv{\scabssage}{\scabssagemin}{\scabssagemax}

\def\scabsscrvggt{2.55}
\def\scabsscrdepth{2.23}
\def\scabsscrpdit{2.01}
\def\scabsscrwtrace{2.55}
\def\scabsscrours{2.38}
\fpmin{\scabsscrmin}{\scabsscrvggt}{\scabsscrdepth}{\scabsscrpdit}{\scabsscrwtrace}
\FPmin{\scabsscrmin}{\scabsscrmin}{\scabsscrours}
\fpmax{\scabsscrmax}{\scabsscrvggt}{\scabsscrdepth}{\scabsscrpdit}{\scabsscrwtrace}
\FPmax{\scabsscrmax}{\scabsscrmax}{\scabsscrours}
\fpnorminv{\scabsscr}{\scabsscrmin}{\scabsscrmax}

\newcommand{\sccolsep}{1.5pt}
\begin{table}[t]
  \centering
  \caption{\textbf{Single-image scene reconstruction.} We evaluate methods that recover complete pixel-aligned geometry, and those that reconstruct the visible surface only as depth maps. }
  \footnotesize
  \setlength{\tabcolsep}{\sccolsep}
  \renewcommand{\arraystretch}{1.15}
  \begin{tabular}{@{}lcccccc@{}}
    \toprule
    & \multicolumn{2}{c}{\textbf{3D-FRONT}}
    & \multicolumn{2}{c}{\textbf{SAGE-10k}}
    & \multicolumn{2}{c}{\textbf{SCRREAM}} \\
    \cmidrule(lr){2-7}
    \textbf{Method} & CD-3D & Rel
      & CD-3D & Rel
      & CD-3D & Rel \\
    \midrule
    VGGT-$\Omega$ & \dashcell{00.0} & \scabsfront{\scabsfrontvggt} & \dashcell{00.0} & \scabssage{\scabssagevggt} & \dashcell{00.0} & \scabsscr{\scabsscrvggt} \\
    Depth Anything 3 & \dashcell{00.0} & \scabsfront{\scabsfrontdepth} & \dashcell{00.0} & \scabssage{\scabssagedepth} & \dashcell{00.0} & \scabsscr{\scabsscrdepth} \\
    PointDiT & \dashcell{00.0} & \scabsfront{\scabsfrontpdit} & \dashcell{00.0} & \scabssage{\scabssagepdit} & \dashcell{00.0} & \textbf{\scabsscr{\scabsscrpdit}} \\
    \midrule
    LaRI & 17.7 & 1.37 & 13.6 & 1.65 & 11.1 & 3.30 \\
    WorldTracing & \scfront{\scfrontwtrace} & \scabsfront{\scabsfrontwtrace} & \scsage{\scsagewtrace} & \scabssage{\scabssagewtrace} & \scscr{\scscrwtrace} & \scabsscr{\scabsscrwtrace} \\
    \textbf{Ours} & \textbf{\scfront{\scfrontours}} & \textbf{\scabsfront{\scabsfrontours}} & \textbf{\scsage{\scsageours}} & \textbf{\scabssage{\scabssageours}} & \textbf{\scscr{\scscrours}} & \scabsscr{\scabsscrours} \\
    \bottomrule
  \end{tabular}%
  \label{tab:scene-recon}
\end{table}

\subsection{Ablation Study}
\label{sec:ablation}
We ablate the design of the generative encoder in Table~\ref{tab:encoder-ablation}. We first evaluate attention design and latent ordering in the spatial layers. In ``Self + cross-attention'', latent vectors first cross-attend to image features, then self-attend to each other. 
Without ordering, joint self-attention performs poorly, as the latent vectors have no
positional encoding. Ordering improves it substantially,
giving the best accuracy with a faster runtime. We then compare ways to aggregate information
across video frames. Inflating the pretrained spatial attention to
attend across all frames performs worst as animated datasets are much smaller than static data, and fine-tuning on them degrades the strong image prior. Adding temporal attention layers while freezing the rest of the model
performs better, but its outputs remain noisy after fine-tuning on video. Our noise-level gate reduces these artifacts, giving
the best geometry and tracking.

\begin{table}[t]
  \centering
  \caption{\textbf{Generative encoder ablations.} The time reported is for per-image inference on an NVIDIA H200.{} Spatial: 200 held-out Objaverse-1 objects. Temporal: ActionBench. Best of eight seeds.}
  \label{tab:encoder-ablation}
  \label{tab:abl-img}
  \label{tab:abl-video}
  \small
  \setlength{\tabcolsep}{2pt}
  \renewcommand{\arraystretch}{1.15}
  \begin{tabular*}{\columnwidth}{@{\extracolsep{\fill}}lccc@{}}
    \toprule
    \textbf{Spatial attn.}  & Latent order
      & Time (s)$\downarrow$ & CD-3D$\downarrow$ \\
    \midrule
    Self + cross-attention & -- & 2.62 & 2.63 \\
    Self + cross-attention & \checkmark & 2.62 & 2.31 \\
    Joint self-attention  & -- & 1.78 & 4.05 \\
    \textbf{Joint self-attention} & \checkmark & 1.78 & \textbf{2.23} \\
    \midrule
    \textbf{Temporal attn.} & Noise gate
      & CD-4D$\downarrow$ & CD-M$\downarrow$ \\
    \midrule
    Inflated attention & -- & 7.47 & 11.52 \\
    Global temporal attention & -- & 5.21 & 10.04 \\
    \textbf{Global temporal attention} & \checkmark
      & \textbf{4.96} & \textbf{9.20} \\
    \bottomrule
  \end{tabular*}
\end{table}

\section{Discussion and Conclusion}
\label{sec:discussion}

\begin{figure}[t]
  \centering
  \includegraphics[width=\linewidth]{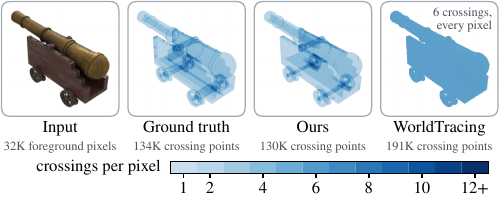}
  \caption{\textbf{Ray--surface intersections per pixel} on a held-out object. Our method predicts varying counts based on image content, while
  WorldTracing~\cite{worldtracing} predicts six crossings at every pixel.}
  \fitvspace{-5mm}
  \label{fig:ray-count}
\end{figure}

We presented an encoder--decoder architecture for complete,
pixel-aligned 3D reconstruction and tracking from videos. Our generative encoder produces a
shared representation at a fixed cost, while the lightweight ray
decoder returns a variable number of surface intersections per ray. This recovers geometry directly in the camera frame
without separate pose regression~\cite{sam3dobjects,triposplat}. By supporting a variable number of intersections per pixel our method can more efficiently allocate its computational budget compared to fixed-layer methods like WorldTracing~\cite{worldtracing}~(Fig.~\ref{fig:ray-count}).

Our method supports independent motion queries for visible or hidden surface points between any pair of frames. While the motion
decoder reads latents from a VAE trained only for geometric
reconstruction, we find that temporally consistent sequences of  latents allow geometry and tracking to share a single representation. This agrees with findings reported in prior work~\cite{actionmesh,difftrack,pointprompting}.
As a data-driven approach without explicit physical constraints, our method may predict physically implausible
geometry and motion in ambiguous hidden regions, and its flow-matching encoder needs 50 denoising steps.
Appendix~\ref{sec:supp:limitations} discusses these limitations, with failure cases and future directions.

\section*{Acknowledgements}
Evangelos Kalogerakis has received funding from the European Research Council (ERC) under the Horizon research and
innovation programme (Grant agreement No.\ 101124742).

{
    \small\linespread{0.972}\selectfont
    \setlength{\bibsep}{0pt plus 0.3pt}  %
    \bibliographystyle{ieeenat_fullname}
    \bibliography{main}
}

\newsavebox{\suppnotebox}
\newlength{\suppnotebar}\setlength{\suppnotebar}{2.5pt}
\newlength{\suppnotepad}\setlength{\suppnotepad}{6pt}
\newcommand{\suppnote}[1]{%
  \begingroup
  \begin{lrbox}{\suppnotebox}%
    \begin{minipage}{\dimexpr\columnwidth-\suppnotebar-2\suppnotepad\relax}#1\end{minipage}%
  \end{lrbox}%
  \setlength{\fboxsep}{\suppnotepad}%
  \par\noindent
  {\color{cvprblue}\rule[\dimexpr-\dp\suppnotebox-\suppnotepad\relax]{\suppnotebar}%
    {\dimexpr\ht\suppnotebox+\dp\suppnotebox+2\suppnotepad\relax}}%
  \colorbox{cvprblue!7}{\usebox{\suppnotebox}}\par
  \endgroup}

\hyphenation{WorldTracing}

\clearpage
\maketitlesupplementary
\appendix

\setcounter{table}{0}
\setcounter{figure}{0}
\setcounter{equation}{0}
\renewcommand{\thetable}{S\arabic{table}}
\renewcommand{\thefigure}{S\arabic{figure}}
\renewcommand{\theequation}{S\arabic{equation}}

\noindent This supplementary document provides details deferred from the main paper:
\begin{itemize}[leftmargin=1.2em, itemsep=1pt, parsep=0pt, topsep=2pt]
  \item Section~\ref{sec:supp:impl} -- implementation details: normalization, architecture, training, inference,
  runtime, and losses.
  \item Section~\ref{sec:supp:data} -- training data for static and animated objects and for scenes.
  \item Section~\ref{sec:supp:exp} -- experiments: benchmarks, metrics, and additional results for video-to-4D
  reconstruction and tracking, single-image object reconstruction, and single-image scene reconstruction.
  \item Section~\ref{sec:supp:ablation} -- ablations of the generative encoder, the ray decoder, and the motion decoder.
  \item Section~\ref{sec:supp:discussion} -- discussion of the number of intersections per ray and of the generative
  encoder in latent space.
  \item Section~\ref{sec:supp:limitations} -- limitations, failure cases, and future work.
\end{itemize}

\section{Implementation Details}
\label{sec:supp:impl}

This section gives the implementation details omitted from Section~\ref{sec:exp:impl}.

\subsection{Camera Frame and Normalization}
\label{sec:supp:norm}
\begin{figure*}[t]
  \centering
  \includegraphics[width=\textwidth]{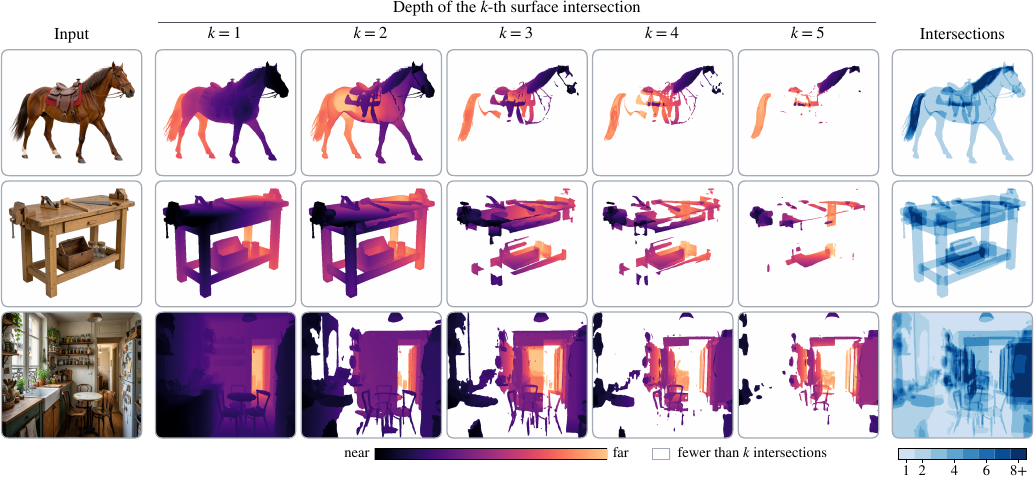}
  \caption{\textbf{Layered pointmaps.} For each pixel, we show the depth of its $k$-th surface intersection along
  the camera ray, with one color range per row. Pixels with fewer than $k$ intersections are white. The first
  intersection is the visible surface, and later ones reveal hidden surfaces, such as the far side of the horse and
  the walls behind the furniture. The last column shows the number of intersections per pixel predicted by our method.}
  \label{fig:supp:layered-pointmap}
\end{figure*}

As in Section~\ref{sec:method:motion}, the geometry of each frame is expressed in its own camera frame, with the
camera at the origin. Intersection depths are measured along the optical axis, so a depth $d$ at pixel $\mathbf u$
gives the 3D point $\mathbf x=d\,\mathbf K^{-1}(u_x,u_y,1)^\top$, where $\mathbf K$ is the camera intrinsic matrix.
Figure~\ref{fig:supp:layered-pointmap} visualizes the resulting layered pointmaps for objects and scenes: the $k$-th
intersection of every pixel forms one layer.

As camera-space coordinates span very different ranges for objects and scenes, we normalize the geometry with an
invertible map chosen for each domain.

\myheading{Objects.} For object-centric data, we use a global
map with constants computed once on the training corpus. The shape encoder receives the points
\begin{equation}
  \tilde{\mathcal{X}} = s\,(\mathcal{X}-\mathbf c),\qquad
  \mathbf c=(0,0,\mu_z),
\end{equation}
and the ray decoder predicts the normalized depth $\tilde d=(d-\mu_z)/\sigma_z$. Here, $\mu_z$ and
$\sigma_z$ are the mean and standard deviation of the depth of the training surfaces, and $s$ is a global scale.

\myheading{Scenes.} Scene extents vary much more across rooms, so we normalize each view separately. We keep the
camera at the origin and scale the view so that its farthest surface point inside the camera frustum lies at
distance 0.95:
\begin{equation}
  \tilde{\mathcal{X}} = s_v\,\mathcal{X},\qquad
  s_v=\frac{0.95}{\max_{\mathbf p\in\mathcal M}\lVert\mathbf p\rVert},
\end{equation}
where $\mathcal M$ is the scene surface inside the frustum. The ray decoder predicts the scaled depth
$\tilde d=s_v\,d$.

Both maps are invertible. For objects, the constants are fixed, so we map the output back to camera space at
inference. For scenes, $s_v$ depends on the unknown scene extent, so the scene model recovers geometry up to scale.

\subsection{Architecture Details}
\label{sec:supp:arch}

\myheading{Generative encoder.} Each RGB frame is resized to $504\times504$, and its image features $\vect{f}_t$ come
from two sources: the last four layers of a frozen MoGe ViT-L/14 backbone~\cite{moge}, which gives a strong geometry
prior, and an RGB patch embedding trained from scratch, which keeps low-level image details. Both use $14\times14$
patches, and we concatenate them along the channel dimension. The model consists of 24 DiT blocks, each with one
spatial attention layer and one temporal attention layer, followed by a feed-forward network. Each attention layer has
width 1,024 and 16 heads. The diffusion timestep $\tau$ is injected via adaptive layer normalization
(AdaLN)~\cite{dit}. The generative encoder has 476M parameters.

\myheading{Positional encoding.} At the input, we add to the $j$-th latent vector of the ordered sequence
(Section~\ref{sec:method:training}) a Fourier embedding of the $j$-th point of the 3D Sobol sequence. In every spatial
attention layer, we then apply a learned rotary position embedding~\cite{repo}: a small MLP predicts a 3D position for
each token, image feature or latent vector, from its features, and the queries and keys are rotated by a 3D
RoPE~\cite{rope} at this position. As image features and latent vectors share no natural coordinate system, we learn
these positions end to end with the DiT (Section~\ref{sec:supp:abl:encoder}).

\myheading{Shape encoder.} The shape encoder takes each surface point as Fourier features of its position together
with its normal. Its attention layers have width 512, and it has 28.4M parameters.

\myheading{Ray decoder.} The ray decoder has width 1,024 and eight attention heads. It first processes the latent set
of a frame with 16 self-attention blocks, computed once and cached for all rays of the frame. A count query then
predicts the number of intersections of each ray, and the depth of each intersection is predicted as a mixture of four
Gaussians, following MDA~\cite{bian2026mda}. Near a depth discontinuity, the components can place their depths on both
surfaces instead of between them. At inference, we take the component depth with the highest density under the
mixture, rather than the weighted average, which would give flying points between the two surfaces. The decoder has
270M parameters.

\myheading{Motion decoder.} The motion decoder processes the latents of all frames of a clip together, with 16
attention blocks of width 1,024 and eight heads. Following VGGT~\cite{vggt}, the blocks alternate between frame
attention, within each frame, and global attention, across all frames of the clip. They are computed once per clip
and cached for all query points. The displacement of each query point is predicted as a mixture of four components,
as for the depths of the ray decoder, and we use the most likely component at inference. The motion decoder has 225M
parameters.

\myheading{Scene model.} For the scene experiments of Table~\ref{tab:scene-recon}, we retrain the shape VAE and the
generative encoder on scene data (Section~\ref{sec:supp:data:scene}), starting from the object models. The
architecture is the same, except that the latent set has 4,096 vectors instead of 2,048, which represent the larger
and more cluttered scenes better.

\subsection{Training and Inference}
\label{sec:supp:train}
We train all networks on 40 NVIDIA H200 GPUs with bfloat16 mixed precision and
FlashAttention-3~\cite{flashattention3}, and keep an exponential moving average of the weights with a decay of 0.9995.
The shape VAE uses 640 views per batch (about 2 days). The generative encoder uses 640 images per batch in the spatial
stage (about 3 days) and 80 clips of 16 frames per batch in the temporal stage (about 1.5 days). The motion decoder
uses 160 clips per batch (about 2 days). At every step, the shape encoder reads 51,200 points with their normals,
sampled uniformly on the mesh surface and normalized as in Section~\ref{sec:supp:norm}.

\myheading{Augmentation.} We apply photometric jitter, noise, blur, and JPEG compression to the input images, and
flip them horizontally together with the geometry. For amodal prediction, we hide part of the object in some training images behind a random shape or beyond the
image border, keeping the complete geometry as the target. For video, we randomly sample a 16-frame clip from each 32-frame
animation, with a fixed or random step of one or two frames. We also randomly flip the time direction, reversing the
motion.

\myheading{Motion decoder.} During training, the motion decoder reads the latents that the shape encoder produces from
the mesh of each frame. For each clip, we sample query points on four source frames, always including the first, and
supervise their displacements to the other 15 frames. At inference, the decoder reads the latents generated by the
generative encoder, which we sample with 50 Euler steps and a classifier-free guidance scale of 7.

\myheading{Longer clips.} Although trained on 16-frame clips, the generative encoder runs zero-shot on longer clips in
a single pass, which we tested up to 96 frames. Each frame then attends to the first frame and to a window of 15
frames around it, so the cost grows linearly with the number of frames.

\subsection{Runtime}
\label{sec:supp:runtime}
Table~\ref{tab:supp:runtime} reports the runtime on one NVIDIA H200, averaged over five runs on one ActionBench
clip. Most of the time is spent in the 50 sampling steps of the generative encoder. Once the latents are sampled, the
query decoders are fast: the ray decoder reads out every foreground pixel of a frame in a fraction of a second.
The decoders process the latents only once and cache the result, so each query only needs a short cross-attention
readout. For single-image reconstruction, which has no temporal layers, the generative encoder takes about 1.8\,s per
image (Table~\ref{tab:encoder-ablation}).

\begin{table}[t]
  \centering
  \caption{\textbf{Runtime of our video model} on one NVIDIA H200 for a 16-frame clip, with the peak GPU memory of
  each part. Sampling the 3D latents takes most of the time.}
  \footnotesize
  \setlength{\tabcolsep}{3pt}
  \renewcommand{\arraystretch}{1.15}
  \begin{tabular*}{\columnwidth}{@{\extracolsep{\fill}}llcc@{}}
    \toprule
    \textbf{Part} & \textbf{Workload} & \textbf{Time (s)} & \textbf{Mem.\ (GiB)} \\
    \midrule
    Generative encoder & 16 frames, 50 steps & 40.3 & 12.4 \\
    Ray decoder & 1 frame, all object pixels & 0.12 & 8.0 \\
    Motion decoder & 10K points, 15 frames & 1.9 & 8.4 \\
    \midrule
    Full clip & 16 frames & $\approx$44 & 12.4 \\
    \bottomrule
  \end{tabular*}
  \label{tab:supp:runtime}
\end{table}

\subsection{Losses}
\label{sec:supp:losses}

This subsection details the terms of Eq.~\eqref{eq:crossing-loss} and the loss of the motion decoder.

\myheading{Queries and targets.} At each iteration, we sample pixels whose ray hits the object. For a pixel with $k$
ground-truth intersections sorted from near to far, we create $k$ intersection queries and supervise the $i$-th query
with the $i$-th intersection.

\myheading{Depth.} With the depth mixture of Section~\ref{sec:supp:arch}, $\mathcal{L}_{\mathrm{Depth}}$ is the
negative log-likelihood of the ground-truth depth $\bar d$ of each query,
\begin{equation}
  \mathcal{L}_{\mathrm{Depth}}=-\alpha\log\sum_{m}\pi_{m}\,
  \mathcal N\bigl(\bar d;\,\mu_{m},\,\alpha/c_{m}\bigr),
\end{equation}
averaged over the queries, where component $m$ has weight $\pi_{m}$, mean $\mu_{m}$, and confidence $c_{m}>1$,
and $\alpha=0.2$ as in MDA~\cite{bian2026mda}.

\myheading{Depth order.} $\mathcal{L}_{\mathrm{Mono}}=\max(0,\,d_i-d_{i+1})^2$, averaged over consecutive
intersections of each ray, where $d_i$ is the depth selected at inference.

\myheading{Count.} $\mathcal{L}_{\mathrm{Count}}$ is the cross-entropy between the predicted distribution over the
number of intersections of a ray and the ground-truth count $k$.

\myheading{Normals.} $\mathcal{L}_{\mathrm{Norm}}=1-\cos\angle(\vect n,\bar{\vect n})$, where $\vect n$ and
$\bar{\vect n}$ are the predicted and ground-truth normals of a query, averaged over the queries that have a
ground-truth normal.

\myheading{KL divergence.} $\mathcal{L}_{\mathrm{KL}}$ is the KL divergence between the posterior of each latent
vector and $\mathcal N(\vect 0,\vect I)$, averaged over the latent dimensions.

\myheading{Motion.} For a query point, each component $m$ predicts its displacements $\delta_{t,m}$ to the target
frames $t$, with confidences $c_{t,m}$ shared by the three axes, and one weight $\pi_{m}$ shared by all frames, so that
a point follows one hypothesis over the clip. $\mathcal{L}_{\mathrm{Motion}}$ is the negative log-likelihood of the
ground-truth displacements,
\begin{equation}
  \mathcal{L}_{\mathrm{Motion}}=-\alpha\log\sum_{m}\pi_{m}\prod_{t}
  \mathcal N\bigl(\bar\delta_{t};\,\delta_{t,m},\,\alpha/c_{t,m}\bigr),
\end{equation}
averaged over the point--frame pairs. At inference, each point follows its component with the largest weight.

\section{Training Data}
\label{sec:supp:data}

\subsection{Object Data}
\label{sec:supp:data:obj}
Static assets train the shape VAE and the spatial stage of the generative encoder, and animated assets train its
temporal stage and the motion decoder (Section~\ref{sec:exp:impl}).

\myheading{Rendering.} Each static asset is centered and scaled to fit the unit cube. We render 24 views per asset from
cameras around and above the object, with path tracing in Blender Cycles~\cite{blender} at $504\times504$ pixels and
random lighting. Each animation is rendered as a 32-frame clip from 16 different cameras. As the raw animations vary
widely in speed, we re-time each one so that its clip moves at a moderate pace.

\myheading{Surface intersections.} We compute the surface intersections of every pixel by depth peeling with the
PyTorch3D rasterizer~\cite{pytorch3d}, which returns every face that the pixel ray passes through, ordered from near
to far. We keep up to 64 intersections per ray, which covers 99.997\% of the rays
(Figure~\ref{fig:supp:crossing-stats}). Each intersection also stores the normal of its face, oriented toward the
camera. For animated assets, we also store the face and barycentric coordinates of each intersection, which give the
position of the same surface point in any other frame. These positions are the targets of the motion decoder.

\subsection{Scene Data}
\label{sec:supp:data:scene}
We train the scene model on two synthetic indoor datasets, 3D-FRONT~\cite{3dfront} and SAGE-10k~\cite{sage10k}, and on
real scans from ScanNet++~\cite{yeshwanth2023scannet++}. Following LaRI~\cite{lari}, we place cameras inside each room
at eye height, with a $62^\circ$ field of view. The synthetic rooms are rendered with path tracing in Blender Cycles,
and for ScanNet++ we use the captured DSLR photos, undistorted to the same field of view. The held-out rooms of
3D-FRONT and SAGE-10k are used only for evaluation.

\myheading{Completing real scans.} The laser scans of ScanNet++ contain many holes, and a model trained on them
reproduces these gaps. We therefore train the scene model in two stages. We first train only on synthetic data, so
that the model learns to predict complete geometry. We then run this model on the ScanNet++ training images and align
its predictions to the scanned geometry, keeping the predicted hidden surfaces only where several views agree and no
sensor ray observed free space. In the second stage, we fine-tune the model on the synthetic data together with these
pseudo-complete real scans.

\section{Experiments}
\label{sec:supp:exp}
\label{sec:supp:eval}

This section gives the benchmarks and metrics behind the results of Section~\ref{sec:exp:results}, together with
additional results. We report the two-way L2 Chamfer distance, $\times100$, with 100K ground-truth points per frame.

\myheading{Video benchmarks.} Objaverse-Anim contains 32 animated Objaverse-1~\cite{objaverse} objects that we hold out
from our training data, with one 16-frame clip each. ActionBench~\cite{actionmesh} has 128 clips of 16 frames, and
Motion80~\cite{motion324} has 80 animated objects, each rendered as a 16-frame clip.

\myheading{Image benchmarks.} For objects, we use 200 Objaverse-1, 100 Toys4K~\cite{toys4k}, and 400
TexVerse~\cite{texverse} held-out objects, and 1,030 GSO~\cite{GSO} objects. Toys4K and GSO have two views per object,
and the other sets one. For scenes, we use 853 views of held-out rooms of 3D-FRONT~\cite{3dfront}, 1,105 views of
held-out rooms of SAGE-10k~\cite{sage10k}, and 460 real images from SCRREAM~\cite{scrream}.

\subsection{Video-to-4D Reconstruction and Tracking}
\label{sec:supp:video}

\subsubsection{Real Videos of Interacting People}
\label{sec:supp:hi4d}

We also evaluate on Hi4D~\cite{hi4d}, which contains real videos of two people in close contact, such as hugging,
dancing, and fighting. Hi4D reconstructs the surface of every frame from 106 calibrated cameras and separates it into
one mesh per person, which we use as the ground-truth geometry. We obtain ground-truth trajectories by carrying points
sampled on the first-frame meshes with the fitted SMPL~\cite{smpl} bodies. We take one 16-frame clip from each of the
100 sequences, from one of the released views, with the camera rotated about its optical center to look at the pair.
Hi4D is not part of our training data. We use the alignment and metrics of Table~\ref{tab:video-tracking-main}, with one prediction
per clip, and also compare with two template-based human methods, SAM 3D Body~\cite{sam3dbody} and
Multi-HMR 2~\cite{multihmr2}, which fit a human body model to each person.

Among template-free methods, our method is the most accurate on every metric and lowers CD-M by 22\% compared with
Mesh4D and ActionMesh (Table~\ref{tab:supp:hi4d}). It also achieves the lowest CD-3D and CD-4D overall, and it is more accurate
than Multi-HMR 2, while SAM 3D Body achieves a lower CD-M. This is notable since our method is trained only on renders
of generic 3D assets, without human-specific data or a body model.

\fpnorminv{\hifdxA}{5.19}{6.83}
\fpnorminv{\hifdxB}{8.35}{9.84}
\fpnorminv{\hifdxC}{16.4}{22.23}
\begin{table}[t]
  \centering
  \caption{\textbf{Quantitative evaluation on Hi4D~\cite{hi4d}.} Reported as CD-3D$\downarrow$, CD-4D$\downarrow$, and
  CD-M$\downarrow$. Template-based methods fit a human body model to each person.}
  \label{tab:supp:hi4d}
  \footnotesize
  \setlength{\tabcolsep}{6pt}
  \renewcommand{\arraystretch}{1.15}
  \begin{tabular}{lccc}
    \toprule
    \textbf{Method} & CD-3D & CD-4D & CD-M \\
    \midrule
    \multicolumn{4}{@{}l}{\emph{Template-based}} \\
    SAM 3D Body~\cite{sam3dbody} & \hifdxA{5.96} & \hifdxB{8.37} & \textbf{\hifdxC{16.40}} \\
    Multi-HMR 2~\cite{multihmr2} & 6.83 & \hifdxB{9.42} & \hifdxC{19.54} \\
    \multicolumn{4}{@{}l}{\emph{Template-free}} \\
    GVFD~\cite{gvf} & 10.18 & 14.58 & 39.23 \\
    Mesh4D~\cite{mesh4d} & 7.07 & 10.19 & 22.23 \\
    Motion 3-to-4~\cite{motion324} & 8.29 & 11.97 & 27.37 \\
    ActionMesh~\cite{actionmesh} & \hifdxA{6.42} & 9.84 & 22.42 \\
    \midrule
    \textbf{Ours} & \textbf{\hifdxA{5.19}} & \textbf{\hifdxB{8.35}} & \hifdxC{17.43} \\
    \bottomrule
  \end{tabular}
\end{table}

\subsubsection{2D Point Tracking}
\label{sec:supp:track2d}

Table~\ref{tab:supp:track2d-crops} evaluates every method on our per-frame object crops, instead of the full frames of
Table~\ref{tab:track2d}. On TAP-Vid-DAVIS, we also take the 16 frames over the whole video, besides the stride of 2 of
DAVIS-FG. ActionMesh~\cite{actionmesh} generates a mesh in a canonical space, so we register its first-frame mesh to the
object mask and to the depth of \mbox{VGGT-$\Omega$}~\cite{vggtomega} with one similarity transform. Our method remains
the most accurate on BADJA and Horse-10, and it is the most accurate 4D method in all four settings.

\fpnorm{\tdcropA}{37.68}{50.21}
\fpnorm{\tdcropB}{36.17}{55.94}
\fpnorm{\tdcropC}{75.37}{83.68}
\fpnorm{\tdcropD}{63.96}{76.12}
\begin{table}[t]
  \centering
  \caption{\textbf{2D point tracking with per-frame crops.} We report $\delta^{x}_{\mathrm{avg}}$ (\%)$\uparrow$, with
  every method on our per-frame object crops instead of the full frames of Table~\ref{tab:track2d}. ActionMesh is
  registered to the camera (Section~\ref{sec:supp:track2d}). Our method is the most accurate on BADJA and Horse-10,
  and the most accurate 4D method in all four settings.}
  \footnotesize
  \setlength{\tabcolsep}{3pt}
  \renewcommand{\arraystretch}{1.15}
  \begin{tabular*}{\columnwidth}{@{\extracolsep{\fill}}lcccc@{}}
    \toprule
    & & & \multicolumn{2}{c}{DAVIS} \\
    \cmidrule(l){4-5}
    \textbf{Method} & \textbf{BADJA} & \textbf{Horse-10} & \textbf{Stride 2} & \textbf{Whole video} \\
    \midrule
    \multicolumn{5}{@{}l}{\emph{2D point trackers}} \\
    AllTracker~\cite{alltracker} & \tdcropA{45.50} & \tdcropB{40.83} & \textbf{\tdcropC{83.68}} & \tdcropD{75.89} \\
    CoWTracker~\cite{cowtracker} & \tdcropA{47.69} & \tdcropB{51.73} & \tdcropC{82.82} & \textbf{\tdcropD{76.12}} \\
    CoTracker3~\cite{cotracker3} & \tdcropA{42.40} & \tdcropB{45.42} & \tdcropC{82.35} & \tdcropD{73.40} \\
    DELTAv2~\cite{deltav2} & 37.68 & 36.17 & \tdcropC{81.44} & \tdcropD{66.13} \\
    \midrule
    \multicolumn{5}{@{}l}{\emph{4D methods}} \\
    Point4D~\cite{point4d} & 29.45 & 18.42 & 48.95 & 33.40 \\
    TrackEverything~\cite{trackeverything} & 24.05 & 22.36 & 55.78 & 34.45 \\
    TrackCraft3R~\cite{trackcraft3r} & 11.76 & 13.31 & 29.95 & 19.37 \\
    ActionMesh~\cite{actionmesh} & 32.15 & 27.64 & 42.31 & 28.65 \\
    \midrule
    \textbf{Ours} & \textbf{\tdcropA{50.21}} & \textbf{\tdcropB{55.94}} & 75.37 & 63.96 \\
    \bottomrule
  \end{tabular*}
  \label{tab:supp:track2d-crops}
\end{table}

\subsubsection{SE(3) Motion}
\label{sec:supp:se3}

The motion decoder also has a rotation head. For each query point and target frame, it outputs a 6D vector, the
first two columns of a rotation matrix, which Gram--Schmidt orthogonalization turns into a valid
rotation~\cite{zhou2019continuity}. Together with the displacement, this rotation gives the SE(3) motion of the point.
The ground truth is the rotation of the mesh triangle that contains the point, from the source frame to the target
frame. We train the head with a robust chordal loss~\cite{hartley2013rotation,charbonnier1994}.

We evaluate it on the 54 HO3D~\cite{ho3d} clips of the MoSE3 benchmark~\cite{mose3}, in which a hand turns a rigid
object in front of a static camera, over the first 16 frames of each clip. Our model takes frames cropped around the
hand and the object, and the dataset intrinsics. For Point4D~\cite{point4d}, which predicts only 3D tracks, we fit a
rigid motion to the tracks of the 16 nearest neighbors of each pixel. Following MoSE3, we align the predictions with
one scale and shift per clip, and report the rotation error (RRE) and the ADD error~\cite{hinterstoisser2012add},
averaged over the 24 motions. MoSE3, a dedicated SE(3) model, is the most accurate on every metric
(Table~\ref{tab:supp:se3}). Our method is second on every metric, ahead of Point4D.

\fpnorminv{\sethreeA}{11.13}{17.25}
\fpnorm{\sethreeB}{54.7}{72.5}
\fpnorminv{\sethreeC}{1.57}{2.31}
\fpnorm{\sethreeD}{77.6}{85}
\begin{table}[t]
  \centering
  \caption{\textbf{Quantitative evaluation of SE(3) motion on HO3D.} Reported as RRE in degrees$\downarrow$, AUC$_r$
  up to $30^\circ$ (\%)$\uparrow$, ADD in cm$\downarrow$, and AUC$_{\mathrm{ADD}}$ up to 10\,cm (\%)$\uparrow$, averaged
  over the 24 motions. Our method uses a single seed per clip, and is second only to MoSE3, a dedicated SE(3)
  model.}
  \footnotesize
  \setlength{\tabcolsep}{8pt}
  \renewcommand{\arraystretch}{1.15}
  \begin{tabular}{@{}lcccc}
    \toprule
    \textbf{Method} & \textbf{RRE} & \textbf{AUC$_r$} & \textbf{ADD} & \textbf{AUC$_{\mathrm{ADD}}$} \\
    \midrule
    Point4D~\cite{point4d} & 17.25 & 54.7 & 2.31 & 77.6 \\
    MoSE3~\cite{mose3} & \textbf{\sethreeA{11.13}} & \textbf{\sethreeB{72.5}} & \textbf{\sethreeC{1.57}} & \textbf{\sethreeD{85.0}} \\
    \midrule
    \textbf{Ours} & \sethreeA{13.97} & \sethreeB{65.4} & \sethreeC{2.00} & \sethreeD{80.2} \\
    \bottomrule
  \end{tabular}
  \label{tab:supp:se3}
\end{table}

\subsubsection{Global Tracking}
\label{sec:supp:global-tracking}

\begin{figure*}[t]
  \centering
  \includegraphics[width=\textwidth]{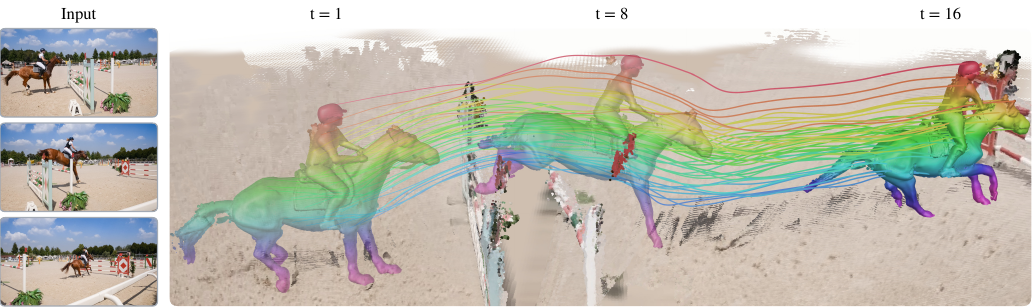}
  \caption{\textbf{Global tracking.} We place our pixel-aligned geometry and tracks in the global frame of a static
  scene reconstructed by VGGT-$\Omega$~\cite{vggtomega}. The object is shown at three time steps from a fixed
  viewpoint, with earlier ones faded, together with a subset of its 3D tracks.}
  \label{fig:supp:fusion}
\end{figure*}

We can track a dynamic object in a global coordinate frame shared with the static scene. A feed-forward visual geometry model~\cite{vggtomega,depthanything3} estimates the depth and camera pose of every
frame, and we fuse the static part, outside the object mask, into one point cloud. As our complete tracks are
pixel-aligned in the camera frame of each frame, we only scale our points by the median ratio between the estimated
depth and ours over the visible object pixels, and then apply the camera pose. This takes about 0.3\,s per clip on a
CPU. Figure~\ref{fig:supp:fusion} shows the resulting complete tracks together with the static scene.

\subsubsection{Amodal Tracking}
\label{sec:supp:amodal-track}

\begin{figure*}[t]
  \centering
  \includegraphics[width=\textwidth]{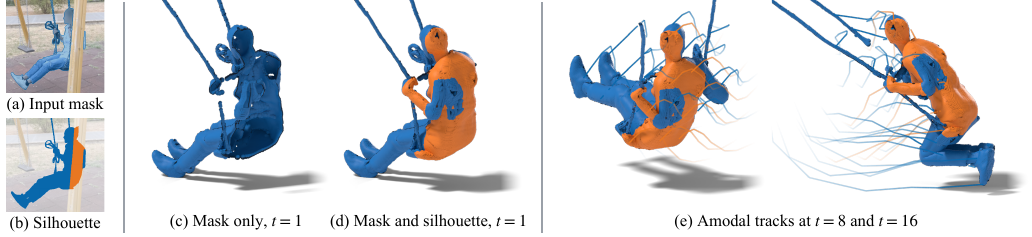}
  \caption{\textbf{Amodal tracking.} In the first frame, the post hides the back of the woman (a). We predict her full
  silhouette (b), where blue marks the input mask and orange the part added by our prediction. Querying only the input mask leaves
  her back open (c), while adding the predicted silhouette completes it (d). The completed surface is then tracked over the
  clip like the rest of the object (e).}
  \label{fig:supp:amodal-track}
\end{figure*}

In the main paper, hidden surfaces are mostly those that an object hides by itself, such as its back. In real videos, an
object can also be hidden behind another object. The input mask then covers only its visible part, and querying the ray
decoder at the pixels of this mask misses the occluded part (Figure~\ref{fig:supp:amodal-track}c).

Our generative encoder is trained on partly hidden objects with complete geometry as the target
(Section~\ref{sec:supp:train}), so its latents also describe the occluded part. To find the pixels that this part covers,
we fine-tune a copy of the count head of the ray decoder to predict zero intersections for rays that miss the object. All
pixels with at least one predicted intersection form the full silhouette of the object, including its occluded part.

We query the ray decoder on the union of the input mask and the predicted silhouette in the first frame, and the
motion decoder then tracks all resulting points through the clip. Both decoders are unchanged, and no mask of the
occluder is needed. In Figure~\ref{fig:supp:amodal-track}, the back of the woman is hidden by the post in the first frame,
but it is reconstructed and follows her motion. The swing in Figure~\ref{fig:teaser} is obtained in the same way.

\myheading{Evaluation on single images.} We measure the reconstruction of occluded objects on single images, where
ground truth is available. We build occluded versions of the Objaverse-1, Toys4K, and GSO benchmarks of
Table~\ref{tab:supp:image-all} by pasting the silhouette of another object over each image, so that it hides 15--40\% of
the object. The ground truth remains the complete mesh. Amodal3R~\cite{amodal3r} takes the masks of the visible part
and of the occluder as additional inputs, and we give LaRI and WorldTracing the ground-truth silhouette of the full object. Our
method receives no mask and decodes the silhouette that it predicts. It still achieves the lowest error on all
three benchmarks (Table~\ref{tab:supp:amodal}). Without partly hidden objects in training, our error is almost twice as
high.

\fpnorminv{\amoA}{3.02}{5.59}
\fpnorminv{\amoB}{2.58}{5.12}
\fpnorminv{\amoC}{3.63}{6.95}
\begin{table}[t]
  \centering
  \caption{\textbf{Single-image reconstruction of occluded objects.} CD-3D$\downarrow$ on the occluded images, using a single seed per image. Our method takes no mask as input and achieves the lowest error.}
  \label{tab:supp:amodal}
  \footnotesize
  \setlength{\tabcolsep}{6pt}
  \renewcommand{\arraystretch}{1.15}
  \begin{threeparttable}
  \begin{tabular}{@{}lccc}
    \toprule
    \textbf{Method} & \textbf{Objaverse-1} & \textbf{Toys4K} & \textbf{GSO} \\
    \midrule
    LaRI$^\dagger$~\cite{lari} & 7.08 & 6.53 & 7.56 \\
    WorldTracing$^\dagger$~\cite{worldtracing} & \amoA{5.58} & 5.12 & \amoC{6.14} \\
    Amodal3R~\cite{amodal3r} & \amoA{4.35} & \amoB{3.69} & \amoC{6.19} \\
    \midrule
    Ours w/o occluder aug. & 5.59 & \amoB{4.87} & 6.95 \\
    \textbf{Ours} & \textbf{\amoA{3.02}} & \textbf{\amoB{2.58}} & \textbf{\amoC{3.63}} \\
    \bottomrule
  \end{tabular}
  \begin{tablenotes}[flushleft]
    \item[$\dagger$] Given the ground-truth amodal silhouette.
  \end{tablenotes}
  \end{threeparttable}
\end{table}

\subsection{Single-Image Object Reconstruction}
\label{sec:supp:objects}

Table~\ref{tab:supp:image-all} compares our method with six object-centric 3D generators and three
pixel-aligned methods on the benchmarks of Table~\ref{tab:image-reconstruction}. Our method achieves the lowest error
on all four benchmarks. At 1.8\,s per image, it is also faster than every baseline except LaRI, whose error is more
than twice ours.

\fpnorminv{\imgallA}{2.08}{2.5}
\fpnorminv{\imgallB}{1.86}{2.44}
\fpnorminv{\imgallC}{2.52}{3.08}
\fpnorminv{\imgallD}{2.44}{2.98}
\fpnorminv{\imgallE}{0.13}{4.4}
\begin{table}[t]
  \centering
  \caption{\textbf{Single-image 3D reconstruction with all baselines.} We report CD-3D$\downarrow$ on complete
  geometry, with the best of eight seeds per image for generative methods. Time is the median time per sample in
  seconds on one NVIDIA H200. Our method achieves the lowest error on all four benchmarks, and is faster than every
  baseline except LaRI.}
  \footnotesize
  \setlength{\tabcolsep}{2.8pt}
  \renewcommand{\arraystretch}{1.15}
  \begin{tabular}{@{}lccccc}
    \toprule
    \textbf{Method} & \textbf{Objaverse-1} & \textbf{Toys4K}
    & \textbf{GSO} & \textbf{TexVerse} & \textbf{Time}$\downarrow$ \\
    \midrule
    \multicolumn{6}{@{}l}{\emph{Object-centric}} \\
    TRELLIS~\cite{Xiang2024Structured3L} & 2.50 & 2.46 & 3.46 & 3.39 & \imgallE{3.9} \\
    TripoSG~\cite{Li2025TripoSGH3} & 3.46 & 2.96 & 3.83 & 3.82 & 5.3 \\
    Hunyuan3D-2.1~\cite{hunyuan3d21} & 2.51 & \imgallB{2.27} & \imgallC{2.96} & \imgallD{2.93} & 15.8 \\
    SAM 3D~\cite{sam3dobjects} & 3.12 & 2.76 & 3.52 & 3.48 & 7.9 \\
    TRELLIS.2~\cite{Xiang2025NativeAC} & \imgallA{2.30} & 2.44 & 3.08 & \imgallD{2.81} & 6.8 \\
    TripoSplat~\cite{triposplat} & \imgallA{2.46} & \imgallB{2.34} & \imgallC{3.01} & 2.98 & 4.4 \\
    \midrule
    \multicolumn{6}{@{}l}{\emph{Pixel-aligned}} \\
    Pixal3D~\cite{pixal3d} & 3.53 & 3.15 & 4.52 & 3.86 & 15.1 \\
    LaRI~\cite{lari} & 6.25 & 5.58 & 6.65 & 6.32 & \textbf{\imgallE{0.13}} \\
    WorldTracing~\cite{worldtracing} & 3.57 & 3.30 & 4.24 & 4.16 & 4.4 \\
    \midrule
    \textbf{Ours} & \textbf{\imgallA{2.08}} & \textbf{\imgallB{1.86}} & \textbf{\imgallC{2.52}} & \textbf{\imgallD{2.44}} & \imgallE{1.8} \\
    \bottomrule
  \end{tabular}
  \label{tab:supp:image-all}
\end{table}

\subsection{Single-Image Scene Reconstruction}
\label{sec:supp:scenes}

Table~\ref{tab:supp:scene-all} extends Table~\ref{tab:scene-recon} with more visible-only methods
(MoGe-2~\cite{moge2}, MDA~\cite{bian2026mda}, and MoGe-3~\cite{moge3}) and complete methods (Nova3r~\cite{nova3r} and
VolFill~\cite{volfill}). Our method achieves the lowest error on complete geometry on every benchmark, and on the
visible surface except on SCRREAM, where MoGe-3 is more accurate.

\fpnorminv{\sceneallA}{3.2}{4.4}
\fpnorminv{\sceneallB}{6.8}{13.7}
\fpnorminv{\sceneallC}{3.4}{5}
\fpnorminv{\sceneallD}{5.3}{9.8}
\fpnorminv{\sceneallE}{3.1}{3.9}
\fpnorminv{\sceneallF}{5.4}{10.2}
\begin{table}[t]
  \centering
  \caption{\textbf{Single-image scene reconstruction with all baselines.} We report CD-3D$\downarrow$ on the
  visible surface (Vis.) and on all surfaces (All). Generative methods report the best of eight seeds per image,
  selected by CD-3D on all surfaces.}
  \footnotesize
  \setlength{\tabcolsep}{5.5pt}
  \renewcommand{\arraystretch}{1.15}
  \begin{threeparttable}
  \begin{tabular}{@{}lcccccc}
    \toprule
    & \multicolumn{2}{c}{\textbf{3D-FRONT}} & \multicolumn{2}{c}{\textbf{SAGE-10k}}
    & \multicolumn{2}{c}{\textbf{SCRREAM}} \\
    \cmidrule(lr){2-3}\cmidrule(lr){4-5}\cmidrule(lr){6-7}
    \textbf{Method} & Vis. & All & Vis. & All & Vis. & All \\
    \midrule
    \multicolumn{7}{@{}l}{\emph{Visible-only}} \\
    MoGe-2~\cite{moge2} & 4.9 & -- & 5.3 & -- & \sceneallE{3.7} & -- \\
    Depth Anything 3~\cite{depthanything3} & 4.4 & -- & \sceneallC{4.7} & -- & 4.0 & -- \\
    MDA~\cite{bian2026mda} & 4.9 & -- & 5.1 & -- & 3.9 & -- \\
    VGGT-$\Omega$~\cite{vggtomega} & 5.2 & -- & 5.5 & -- & 4.5 & -- \\
    PointDiT$^\dagger$~\cite{pointdit} & 4.8 & -- & 5.0 & -- & 3.9 & -- \\
    MoGe-3~\cite{moge3} & \sceneallA{4.3} & -- & \sceneallC{4.6} & -- & \textbf{\sceneallE{3.1}} & -- \\
    \midrule
    \multicolumn{7}{@{}l}{\emph{Complete}} \\
    LaRI~\cite{lari} & 5.4 & 17.7 & 6.1 & 13.6 & 5.5 & 11.1 \\
    Nova3r~\cite{nova3r} & 7.4 & \sceneallB{11.5} & 8.6 & \sceneallD{9.3} & 5.6 & \sceneallF{7.8} \\
    VolFill~\cite{volfill} & 5.6 & \sceneallB{10.4} & 5.6 & \sceneallD{7.3} & 4.3 & \sceneallF{6.4} \\
    WorldTracing~\cite{worldtracing} & \sceneallA{4.2} & 13.7 & 5.1 & 9.8 & 4.2 & 10.2 \\
    \midrule
    \textbf{Ours} & \textbf{\sceneallA{3.2}} & \textbf{\sceneallB{6.8}} & \textbf{\sceneallC{3.4}} & \textbf{\sceneallD{5.3}} & \sceneallE{3.4} & \textbf{\sceneallF{5.4}} \\
    \bottomrule
  \end{tabular}
  \begin{tablenotes}[flushleft]
    \item[$\dagger$] PointDiT's public code is deterministic by default (zero initial noise).
  \end{tablenotes}
  \end{threeparttable}
  \label{tab:supp:scene-all}
\end{table}

\section{Ablations}
\label{sec:supp:ablation}

This section ablates the generative encoder, the ray decoder, and the motion decoder.

\subsection{Generative Encoder}
\label{sec:supp:abl:encoder}
Table~\ref{tab:supp:encoder-spatial} ablates the image backbone and the positional encoding of the generative encoder
(Section~\ref{sec:supp:arch}). To save compute, these runs, including our model, use a shorter schedule of 50K
iterations on single images. MoGe~\cite{moge} features give a lower error than \mbox{DINOv2}~\cite{dinov2}, thanks to
their strong geometric prior, and MoGe-3~\cite{moge3} performs similarly to MoGe, so we use MoGe by default. Our learned
rotary positions also give a lower error than a fixed RoPE in camera-ray coordinates, similar to
RayRoPE~\cite{rayrope}, in which each image feature relates equally to all latent vectors along its ray.
Section~\ref{sec:supp:disc:generative} discusses the regression encoder of the table.

\begin{table}[t]
  \centering
  \caption{\textbf{Spatial ablations of the generative encoder.} Each row changes one design choice of our encoder. Single-image
  reconstruction on the 200 held-out Objaverse-1 objects, with the shorter training schedule and the best of eight
  seeds per image. The last column gives the change in CD-3D relative to ours.}
  \label{tab:supp:encoder-spatial}
  \footnotesize
  \setlength{\tabcolsep}{6pt}
  \renewcommand{\arraystretch}{1.15}
  \begin{tabular}{lcc@{}}
    \toprule
    Variant & CD-3D$\downarrow$ & vs.\ ours \\
    \midrule
    \textbf{Ours}: MoGe, learned, generative & \textbf{2.67} & -- \\
    \midrule
    \multicolumn{3}{@{}l}{\textit{Image backbone}} \\
    \quad MoGe $\to$ DINOv2 & 2.78 & +4\% \\
    \quad MoGe $\to$ MoGe-3 & 2.68 & +0\% \\
    \multicolumn{3}{@{}l}{\textit{Positional encoding}} \\
    \quad Learned $\to$ fixed ray RoPE & 2.91 & +9\% \\
    \multicolumn{3}{@{}l}{\textit{Formulation}} \\
    \quad Generative $\to$ regression & 3.56 & +33\% \\
    \bottomrule
  \end{tabular}
\end{table}

\subsection{Ray Decoder}
\label{sec:supp:abl:ray}

\myheading{Decoder design.} Table~\ref{tab:supp:decoder-design} compares ways to read the surface intersections of a
ray from the 3D latent set. \emph{SDF ray casting} (row a) uses the signed distance field of a pretrained shape
autoencoder~\cite{Li2025TripoSGH3} zero-shot and marches along each ray to find its surfaces. The
\emph{autoregressive decoder} (row b) predicts the intersection depths of a ray from near to far, one at a time, each
conditioned on the previous one, and a stop head decides when the ray ends. Our decoder first predicts the number of
intersections and then decodes all their depths in parallel, with (row d) or without (row c) self-attention among the
queries of a ray. Ray attention does not significantly change CD-3D, but it keeps the depths of a ray in order: it
halves the rays in which a deeper query predicts a shallower depth.

\begin{table}[t]
  \centering
  \caption{\textbf{Ray decoder design.} CD-3D$\downarrow$ on the 200 held-out Objaverse-1 objects, with latents
  encoded from the ground-truth mesh, and decoding time per view on an NVIDIA H200. Ray attention is self-attention among
  the intersection queries of a ray. We did not optimize SDF ray casting for speed.{} Time is measured when decoding at $336\times336$ resolution.}
  \label{tab:supp:decoder-design}
  \footnotesize
  \setlength{\tabcolsep}{6pt}
  \renewcommand{\arraystretch}{1.15}
  \begin{tabular}{lcc@{}}
    \toprule
    \textbf{Decoder} & CD-3D$\downarrow$ & Time (s)$\downarrow$ \\
    \midrule
    (a) SDF ray casting, zero-shot~\cite{Li2025TripoSGH3} & 1.47 & 8.3 \\
    (b) Autoregressive & 1.21 & 0.074 \\
    (c) Parallel, no ray attention & 1.10 & \textbf{0.033} \\
    \midrule
    (d) \textbf{Ours}: parallel, ray attention & \textbf{1.08} & 0.049 \\
    \bottomrule
  \end{tabular}
\end{table}

\subsection{Motion Decoder}
\label{sec:supp:abl:motion}
\begin{figure}[t]
  \centering
  \includegraphics[width=0.9\columnwidth]{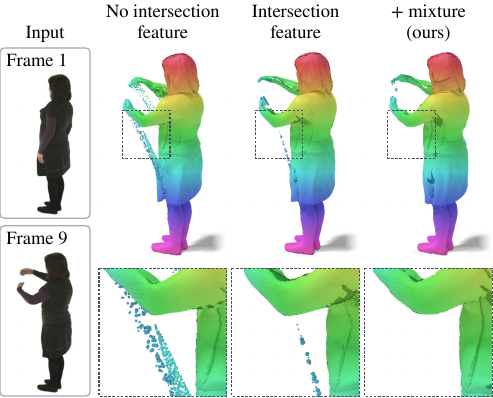}
  \caption{\textbf{Qualitative ablation of the motion decoder.} Tracked points at frame 9 of an in-the-wild video
  (input: frames 1 and 9), seen from the input camera. The bottom row enlarges the gap between the raised arm and the
  body.
  The intersection feature reduces the flying points, and the mixture removes them.}
  \label{fig:supp:motion-floaters}
\end{figure}

We ablate the intersection feature $\vect{h}_j$ in the motion query (Eq.~\eqref{eq:motion-query}) and the mixture
distribution over displacements (Figure~\ref{fig:supp:motion-floaters}). Where two surfaces touch in the first frame,
such as an arm resting on the body, points on both surfaces have almost the same position. Without $\vect{h}_j$, the
decoder cannot tell which surface a point belongs to, so it predicts an average of the two motions, which leaves
flying points between the surfaces as they separate. The intersection feature tells the decoder which surface the
point lies on and reduces this ambiguity. With the mixture, the decoder selects one of four hypotheses instead of
averaging them, so each point follows one of the two surfaces rather than staying in the gap. On the three video
benchmarks, the overall tracking accuracy is nearly unchanged across the variants.

\section{Discussion}
\label{sec:supp:discussion}

This section discusses two design choices behind complete, pixel-aligned geometry: how many intersections the
representation holds per ray, and why we generate it in a latent space.

\subsection{How Many Intersections per Ray?}
\label{sec:supp:disc:layers}

\begin{figure}[t]
  \centering
  \includegraphics[width=\linewidth]{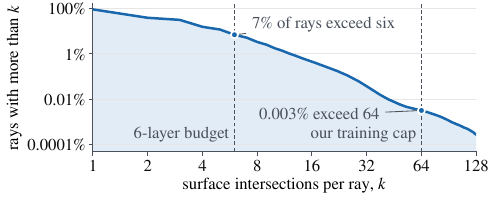}
  \caption{\textbf{Surface intersections per ray} in 40K random Objaverse-1 training views. We plot the share of
  rays with more than $k$ intersections. A six-layer budget misses 7\% of the rays, while our training cap of 64
  covers 99.997\% of them.}
  \label{fig:supp:crossing-stats}
\end{figure}

\begin{figure}[t]
  \centering
  \includegraphics[width=0.85\linewidth]{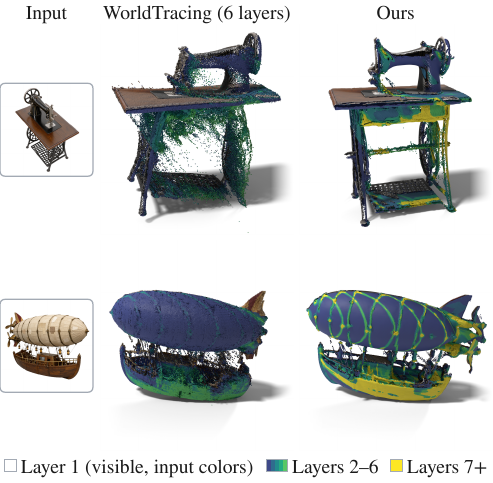}
  \caption{\textbf{What a fixed layer budget misses.} WorldTracing's six-layer prediction~\cite{worldtracing} and
  ours, seen from a novel viewpoint. Layers 7 and beyond (yellow) lie outside the budget of WorldTracing.}
  \label{fig:supp:layer-budget}
\end{figure}

Rays with many surface intersections are common: in our Objaverse-1 training views, 12\% of the rays intersect more
than five surfaces and 7\% more than six (Figure~\ref{fig:supp:crossing-stats}). Layered pointmap methods predict a
fixed number of layers per pixel: five in LaRI~\cite{lari}, six in WorldTracing~\cite{worldtracing}, and eight in
X-Ray~\cite{hu2024xray}. Such a budget truncates every ray that crosses more surfaces, and limits the hidden surfaces that the model can
represent on complex objects (Figure~\ref{fig:supp:layer-budget}).

Raising the budget is costly for these methods: WorldTracing and X-Ray generate the layers with a denoising model,
which updates the full stack of layers at every step. Our method avoids this by separating generation from readout,
as query-based decoders such as SRT~\cite{srt} and D4RT~\cite{d4rt} do. The generative encoder denoises a fixed set of
latent vectors, regardless of the complexity of the object, and the ray decoder then queries only the intersections
that each ray has. The costly generation thus does not depend on the budget. This also decouples the output resolution
from the input resolution: the ray decoder can read out the same latent set at any image resolution, without
re-running the generative encoder.

\subsection{Why a Generative Encoder in Latent Space?}
\label{sec:supp:disc:generative}

\begin{figure}[t]
  \centering
  \includegraphics[width=0.85\columnwidth]{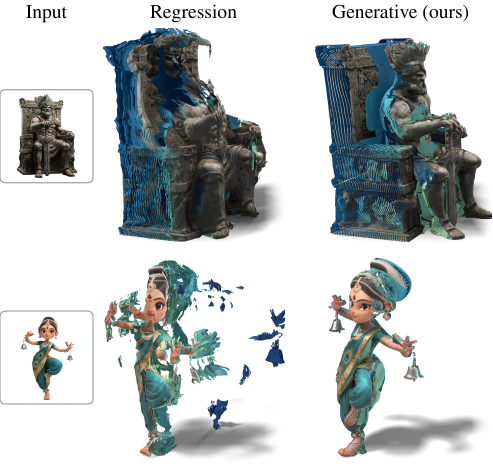}
  \caption{\textbf{Regression vs.\ generative encoder.} The regression encoder averages the possible hidden surfaces
  into blurry, thick layers and flying fragments, while the generative encoder samples one sharp completion.}
  \label{fig:supp:regression-encoder}
\end{figure}

Unlike our method, SRT and D4RT do not reconstruct occluded surfaces. These surfaces are ambiguous, as different
shapes can explain the same input, and a regression encoder only produces the blurry mean of all possibilities. To
verify this, we train a regression encoder with the architecture and the shorter schedule of
Section~\ref{sec:supp:abl:encoder}: it replaces the noise with learned queries, uses a fixed noise level, and predicts
the latents in one pass, trained with a mean squared error. It averages the possible completions into blurry layers
and flying points (Figure~\ref{fig:supp:regression-encoder}) and raises CD-3D by 33\% (formulation row of
Table~\ref{tab:supp:encoder-spatial}). CD-3D understates this failure: a Chamfer distance barely penalizes points spread between the
possible surfaces~\cite{fan2017psgn,achlioptas2018learning}, and a mean shape is often closer to the ground truth than a
plausible but different sample~\cite{zhou2021pvd}. Complete geometry therefore requires a generative model that samples one
plausible completion. We generate in a latent space, rather than in pixel space like X-Ray and WorldTracing, so that
the cost of generation does not depend on the number of intersections.

\section{Limitations and Future Work}
\label{sec:supp:limitations}
\label{sec:supp:failure}

This section discusses the main limitations of our method and directions for future work.

\begin{figure}[t]
  \centering
  \includegraphics[width=\columnwidth]{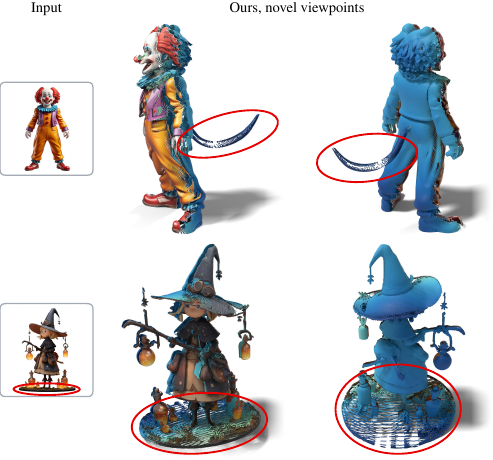}
  \caption{\textbf{Failure cases of geometry.} Our predictions from two novel viewpoints, with hidden surfaces colored
  by depth. Top: the hidden back of the clown is completed with a long tail (red), which is plausible for an animal but
  not for this figure. Bottom: the top of the base is seen at a grazing angle, so few pixels cover it, and its points
  form separate lines with gaps (red).}
  \label{fig:supp:failure-geometry}
\end{figure}

\myheading{Geometry.}
Hidden surfaces are sampled from a learned distribution. In Figure~\ref{fig:supp:failure-geometry} (top), the hidden
back of the clown is completed with a long tail, which is plausible for an animal but not for this figure. Surfaces
seen at a grazing angle are crossed by few camera rays, so their points are sparse
(Figure~\ref{fig:supp:failure-geometry}, bottom).

\myheading{Runtime.}
Most of our runtime is spent in the 50 denoising steps of the generative encoder (Table~\ref{tab:supp:runtime}).
Distilling it into a single step could further reduce its runtime.

\myheading{Outdoor scenes.}
Our method does not perform well on outdoor scenes, because diverse outdoor images paired with high-quality complete
geometry are scarce. A future direction is a pipeline that produces such data, either by generating synthetic outdoor
scenes~\cite{syn4d,omnix} or by completing real scans into accurate pseudo-complete ground truth, as we do for
ScanNet++ (Section~\ref{sec:supp:data:scene}).

\myheading{Multiple views.}
Our method takes a single image or a monocular video and does not support multi-view inputs, unlike
DUSt3R~\cite{dust3r} and VGGT~\cite{vggt}. Moreover, the size of our 3D latent set grows with the number of input
frames. A 3D latent representation whose size is independent of the number of views and the video
length~\cite{surflo}, and from which complete geometry, motion, and camera poses can be generated, is an interesting
research direction.

\end{document}